\pdfoutput=1
\documentclass[a4paper]{mosi}
\usepackage{tabularx}
\usepackage{tikz}
\usetikzlibrary{arrows.meta,positioning}

\newcommand{\etaRL}{\texorpdfstring{$\eta_0$-RL}{ETA0-RL}}
\newcommand{\etaRLb}{\texorpdfstring{{\boldmath$\eta_0$}-RL}{ETA0-RL}}

\hypersetup{
  pdftitle={ETA0-RL: Towards General Embodied Intelligence},
  pdfauthor={OpenETA Team}
}

\title{
\etaRLb\\[2mm]Towards General Embodied Intelligence}
\author{OpenETA Team \quad {\normalfont\small Technical Report \enspace / \enspace December 2026}}

\abstract{%
Building embodied agents that generalize reliably across tasks, environments, and robots has long centered on specialist policies trained from robot demonstrations. Recent frontier multimodal agents point to a complementary paradigm: treating physical manipulation as a native agentic domain solved through perception, code, and tools, so that embodied capability extends a general model alongside its broad intelligence. We introduce \etaRL{}, a general Robot-Use Agent (RUA) trained from \texttt{Qwen3.8-27B} purely via simulation reinforcement learning with verifiable rewards (RLVR) and no human demonstrations. We pair a flexible, transparent robotics environment across general coding harnesses with automated trajectory and environment auditing, allowing RL to orchestrate the model's native reasoning, coding, and control priors through closed-loop physical feedback. Trained purely in simulation, \etaRL{} lifts multi-simulator success from $11.2\%$ to $79.3\%$, generalizes zero-shot across perturbations, coding harnesses, unseen simulators, and physical robot platforms (including an unseen dual-arm embodiment), exhibits emergent physical self-debugging, and improves general spatial reasoning and coding over the base model.%
}

\checkdata[\raisebox{-0.2ex}{\includegraphics[height=2ex]{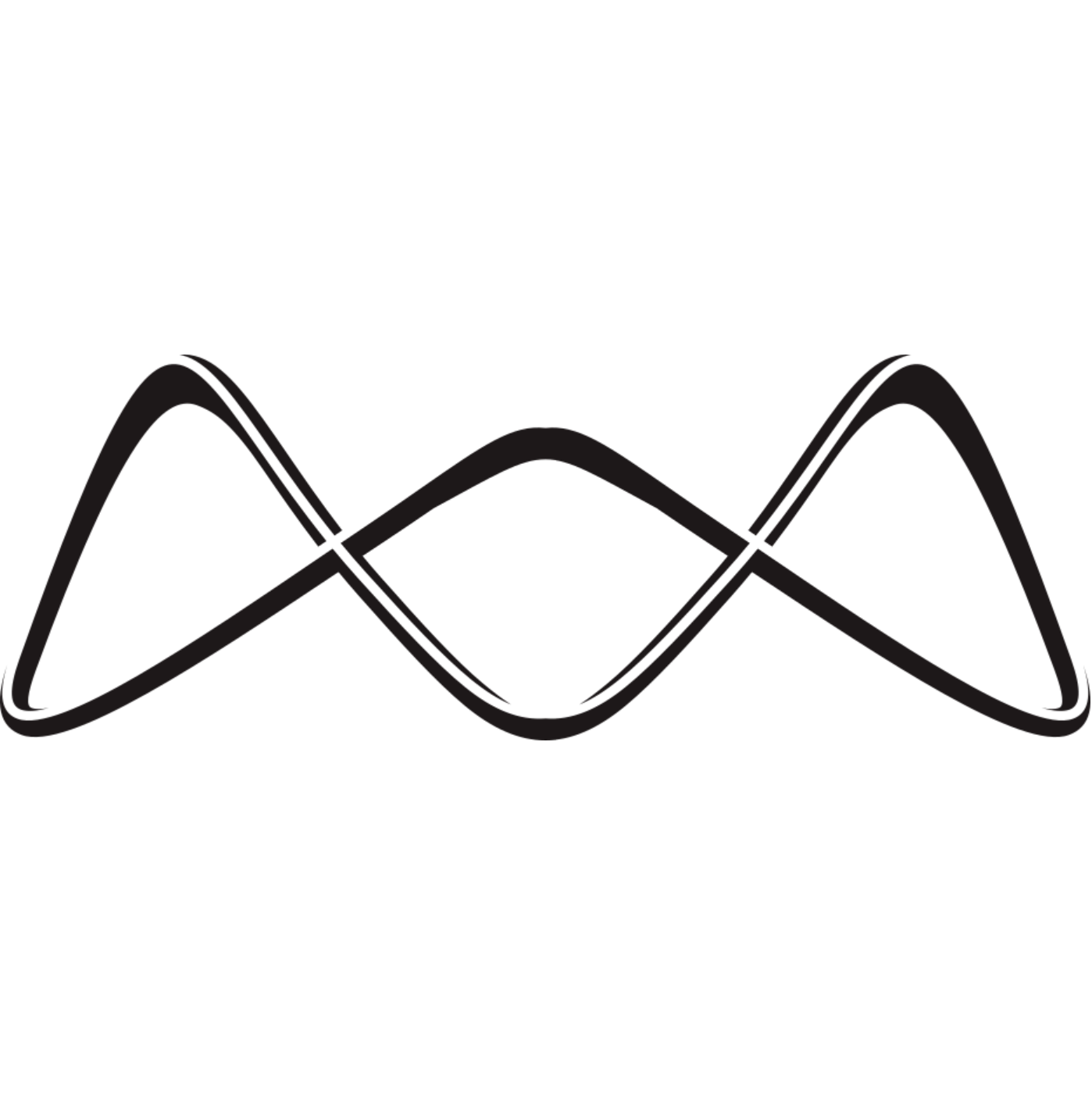}}\enspace Project Page]{\url{https://openmoss.ai/OpenETA-RL/}}
\checkdata[\raisebox{-0.2ex}{\includegraphics[height=2ex]{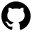}}\enspace Code]{\url{https://github.com/OpenMOSS/OpenETA-RL}}

\renewcommand{\arraystretch}{1.14}

\makeatletter
\patchcmd{\mymaketitle}{\begin{tcolorbox}}{\vspace{-3mm}
\noindent\begin{minipage}{\linewidth}
\centering
\includegraphics[width=0.95\linewidth]{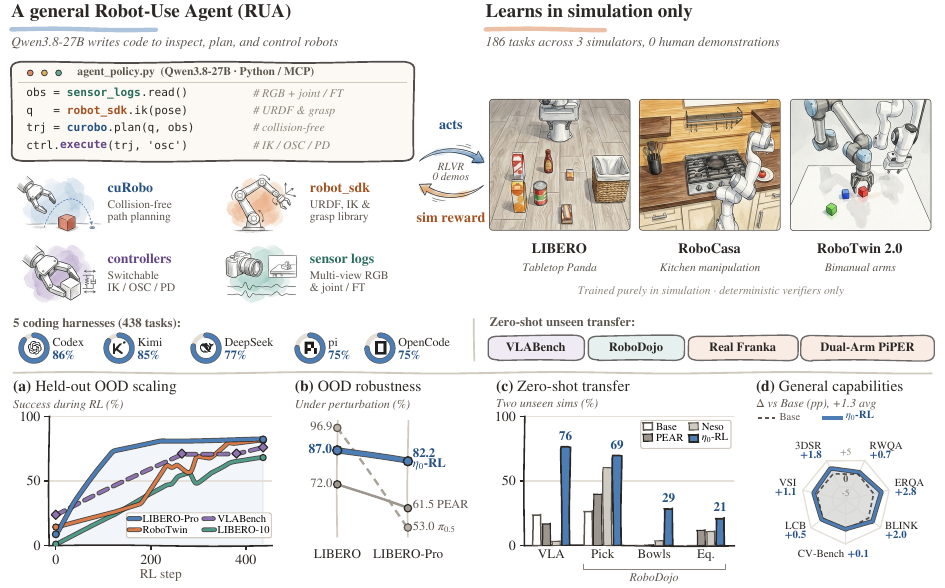}
\vspace{-4pt}
\captionof{figure}{\textbf{Training a general Robot-Use Agent (RUA) via simulation-only RL.}}
\label{fig:teaser}
\end{minipage}
\par\vskip 2mm\begin{tcolorbox}}{}{\GenericError{}{title figure patch failed}{}{}}
\patchcmd{\mymaketitle}{top=20pt, bottom=15pt}{top=11pt, bottom=10pt}{}{}
\makeatother

\begin{document}
\maketitle

\section{Introduction}
\label{sec:rl}

Generalizable physical interaction remains a central challenge in embodied AI. Prevailing Vision--Language--Action (VLA) models\citep{pi0,pi05} and World--Action Models (WAMs)\citep{fastwam,dreamzero} specialize pretrained backbones into dedicated action policies trained on robot data, whereas frontier multimodal agents such as GPT-6~Astra generalize broadly across embodied tasks~\citep{gpt6astra,sensenova_astra,unexpected_robot_policy} while preserving their general multimodal intelligence. Much like 3D modeling or visual design, embodiment can therefore be approached as a flexible agentic domain---building Robot-Use Agents (RUAs) whose physical control extends a general model's native capabilities.

Making embodiment a net gain for a general model calls for post-training that orchestrates its native perception, reasoning, and robotics knowledge. We therefore pair a flexible RL environment---exposing lightweight tools, accessible robotics libraries, and multiple coding harnesses without prescribing fixed solution paths---with simulation-only RL with verifiable rewards (RLVR). Backed by automated online auditing of trajectories and environments to keep simulation rewards reliable, demonstration-free RLVR lets the agent freely combine its existing abilities through closed-loop physical feedback.

\begin{figure}[!t]
\centering
\includegraphics[width=\linewidth]{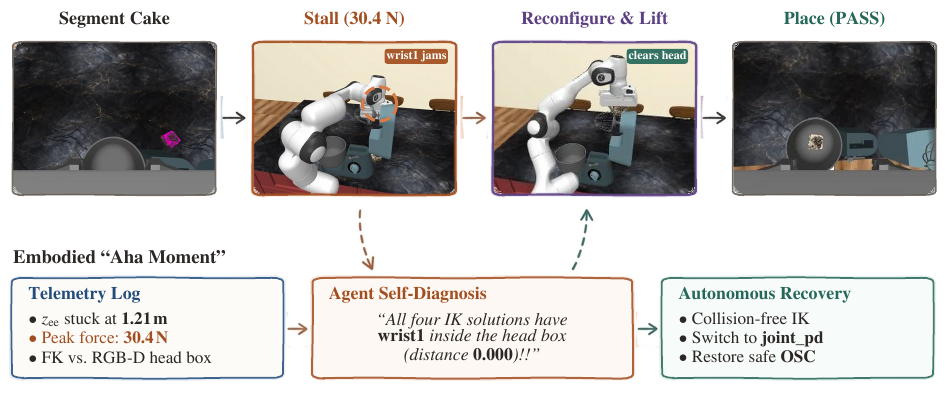}
\caption{\textbf{Embodied ``aha moment'' in RoboCasa (\texttt{PickPlaceCounterToStandMixer}, \texttt{pi} harness).} After stalling at the overhanging mixer head under default operational-space control (transient $30.4\,\mathrm{N}$ contact within sustained-force limits), the policy autonomously inspects the $100\,\mathrm{Hz}$ telemetry log in Python, diagnoses the kinematic wrist collision, switches to \texttt{joint\_pd} to reconfigure the $7$-DoF arm, and restores OSC with a safe null-space posture to complete placement with zero safety violations.}
\label{fig:rl_case9}
\end{figure}

We validate this recipe on \texttt{Qwen3.8-27B}~\citep{qwen38} to obtain \etaRL{}, a general RUA trained purely in simulation on subsets of LIBERO~\citep{libero}, RoboCasa~\citep{robocasa}, RoboTwin~2.0~\citep{robotwin2}, and RoboSuite~\citep{robosuite}. The resulting agent substantially improves success across trained and unseen in-suite tasks, withstands perturbations on LIBERO-Pro~\citep{pro}, and transfers zero-shot to unseen simulators including RoboDojo~\citep{robodojo} and VLABench~\citep{vlabench} (\Cref{fig:teaser}, \Cref{tab:rl}) as well as physical Franka and unseen dual-arm PiPER platforms (\Cref{fig:rl_real,fig:rl_real_demos}). Beyond benchmark success, it transfers seamlessly across coding harnesses, exhibits emergent physical self-debugging (\Cref{fig:rl_case9}), and improves general spatial reasoning and coding (\Cref{tab:rl_qa}).

Our main contributions are threefold:
\begin{itemize}
    \setlength{\itemsep}{1pt}\setlength{\parskip}{0pt}\setlength{\topsep}{2pt}
    \item \textbf{Flexible, agent-native RL environment:} We build a multi-harness sandbox with lightweight tools and accessible robotics libraries for closed-loop control without fixed solution paths.
    \item \textbf{Demonstration-free RLVR with online auditing:} We train via asynchronous simulation-only RL without demonstrations, paired with online coding-agent auditing for prompt--verifier and simulator fixes.
    \item \textbf{Embodied capability as a net gain:} On \texttt{Qwen3.8-27B}, we demonstrate strong OOD, cross-harness, cross-simulator, and sim-to-real generalization alongside emergent physical self-debugging and gains on general spatial and coding benchmarks.
\end{itemize}

\section{Related work}
\label{sec:related}

\textbf{Specialist embodied models (VLAs and WAMs).}
VLAs adapt vision--language backbones via demonstrations or online RL to predict actions~\citep{rt2,openvla,coarse2control,pi0,pi05,corevla,vlarl,rlinfvla}, while WAMs incorporate learned visual dynamics~\citep{gr1,dreamzero,cosmospolicy,fastwam}. Yet binding control to specialist policies underutilizes the backbone's broad knowledge and agentic capabilities, degrading sharply under perturbations (e.g., $\pi_{0.5}$ drops from $96.9\%$ on LIBERO to $53.0\%$ on LIBERO-Pro~\citep{pi05,pro}). Notably, recent analysis~\citep{letitbesimple} shows that conditioned action distributions are relatively compact, placing the primary bottleneck on context and state understanding over action decoding. Multi-turn agentic execution addresses this directly: instead of conditioning passively on raw frames, the model can actively inspect and tune a non-privileged, transparent robotics stack---such as controller layers, URDFs, and camera parameters---for closed-loop reasoning and recovery.

\textbf{Robot-Use Agents (RUAs) and programmatic harnesses.}
Early approaches connected LLMs and VLMs to robots via fixed prompting pipelines---selecting skills, generating control code or spatial constraints~\citep{saycan,inner,code,voxposer,rekep}, and adding visual prompting or failure reflection~\citep{reflect,pivot,moka}. Following strong embodied results from frontier multimodal agents~\citep{gpt6astra,sensenova_astra,unexpected_robot_policy}, recent RUA frameworks adopt multi-turn agentic loops that pair interactive code execution with perception tools, callable policies, or persistent memory~\citep{openeta,aspire,harnessvla,openrua,pyrua_lean,pyrua_real}. When paired with frozen planners, however, spatial grounding and physical recovery remain reliant on proprietary models or external primitives, while bespoke robotics scaffolds limit portability across general-purpose coding harnesses.

\textbf{Agentic RL and simulation-trained RUAs.}
RLVR elicits long-horizon reasoning and multi-turn tool use in language and computer-use agents~\citep{grpo,drgrpo,dapo,webrl,searchr1}, typically yielding strong generalization~\citep{sft_rl,rls_razor}. Among simulation-trained RUAs, PyRUA-Lean Coder~\citep{pyrua_lean} and AgenticRoboRL~\citep{agenticroborl} train within robotics-specific harnesses built around predefined primitives, callable VLAs, or perception APIs, whereas PEAR~\citep{pear} and Neso-27B~\citep{neso} train without programmatic libraries using minimalist end-effector command interfaces. Avoiding both extremes, we expose an accessible, inspectable robotics stack across multiple general-purpose coding harnesses and pair demonstration-free, multi-simulator asynchronous RL with automated online auditing---achieving strong cross-harness and zero-shot cross-simulator transfer alongside general-benchmark gains.

\section{Method}
\label{sec:rl_method_all}

\begin{figure}[!t]
\centering
\includegraphics[width=\linewidth]{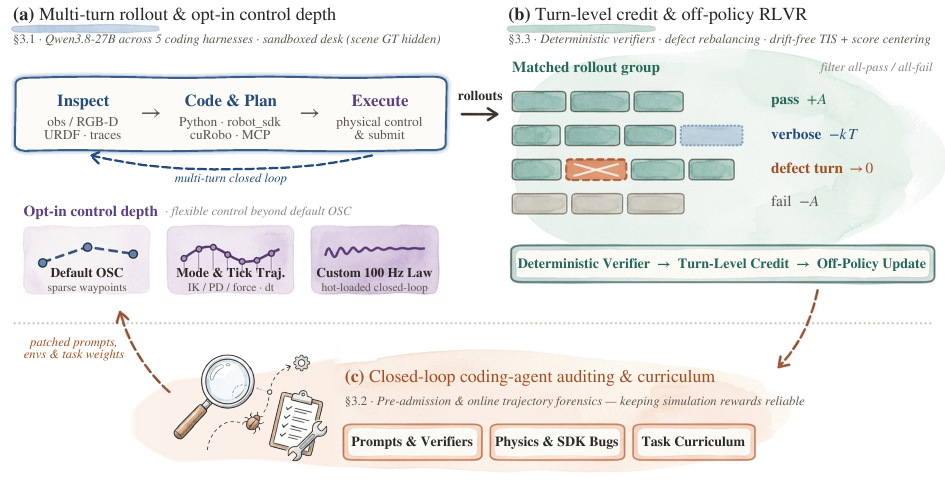}
\caption{\textbf{Overview of the \etaRLb\ method.} (\textbf{a}, \S 3.1) \texttt{Qwen3.8-27B} runs multi-turn rollouts across five coding harnesses inside a sandboxed workspace bridged via four thin MCP operations, paired with a flexible opt-in control stack that defaults to sparse OSC waypoints while letting the agent switch controllers or write custom $100\,\mathrm{Hz}$ closed-loop laws as tasks demand. (\textbf{b}, \S 3.3) Mixed-outcome rollout groups receive deterministic verification, effort-aware length shaping, turn-level defect rebalancing, and drift-free off-policy updates~\citep{grpo,drgrpo,score_centering}. (\textbf{c}, \S 3.2) Pre-admission and online coding agents audit \emph{believed-done} mismatches and failures to patch prompts, verifiers, physics/SDK bugs, and the task curriculum.}
\label{fig:rl_arch}
\end{figure}

We cast embodied manipulation as open-ended problem-solving inside a general-purpose agent workspace, where a multimodal model can freely combine visual inspection, lightweight execution primitives, and programmatic tools across turns. Scaling demonstration-free RLVR in this setting requires addressing three coupled challenges (\Cref{fig:rl_arch}): exposing full-stack control depth without overfitting to a single agent scaffold (\Cref{sec:rl_agent}), maintaining reliable reward supervision in imperfect simulators (\Cref{sec:rl_audit}), and stabilizing off-policy optimization over long multi-turn horizons (\Cref{sec:rl_method}).

\subsection{Agent-native interface and diversification}
\label{sec:rl_agent}

\textbf{Sandboxed coding workspace with lightweight robot tools.}
We rely on each coding harness's native file and shell tools (\texttt{bash}, \texttt{read}, \texttt{write}, \texttt{edit}) alongside standard Python scientific and robotics libraries, avoiding fixed action heads or bespoke tool suites. A kernel-level sandbox isolates the workspace from the persistent simulator process holding privileged scene state, exposing only four stateful boundary operations---\texttt{observe}, \texttt{set\_controller}, \texttt{execute}, and \texttt{submit}---as lightweight Model Context Protocol (MCP) primitives (\Cref{app:interface}). Heavy sensor payloads bypass MCP responses and land directly on disk as workspace files---including rendered camera views, RGB-D arrays, camera calibration, and $100\,\mathrm{Hz}$ proprioceptive traces---allowing the agent to inspect scenes visually or parse telemetry in Python to diagnose tracking errors, contacts, and slips.

\textbf{Transparent robot stack and flexible low-level control.}
The sandbox hides only simulator internals, privileged scene ground truth, and evaluator state, while mounting all onboard robot assets read-only via \texttt{robot\_sdk}: URDF/MJCF geometry, joint and torque limits, coordinate transforms, raw 6-axis wrist wrench streams where available (\Cref{app:ft_sensing}), and the host controller source code. Episodes default to operational-space control (OSC), yet let the agent descend deeper into the control stack as tasks demand: (i)~switching or tuning control modes (joint-PD, IK-PD, or hybrid compliant force control) via \texttt{set\_controller}; (ii)~bypassing built-in interpolators to synthesize tick-level joint or Cartesian trajectories with explicit timestamps, frequencies, stiffness overrides, and force or tracking stop conditions; or (iii)~hot-loading custom closed-loop control laws that run inside the real-time loop over full Jacobians, dynamics matrices, and raw wrench feedback. We also provide opt-in \texttt{cuRobo}~\citep{curobo} access for collision-free motion planning, reachability checks, and batched inverse kinematics (IK).

\textbf{Multi-harness configuration and interface diversification.}
To prevent overfitting to any single scaffold, we train uniformly across five open-source coding harnesses (\texttt{pi}, \texttt{kimi\_code}, \texttt{codex}, \texttt{opencode}, and \texttt{deepseek\_harness}). Without altering core harness logic, we configure each for headless, sandboxed rollouts---disabling cross-episode memory, web or multi-agent tools, and side-channel LLM calls while tuning per-harness context compaction (\Cref{app:harnesses}). Across task groups, we further randomize MCP schema variants and prompt templates, apply dropout to read-only verifier criteria and \texttt{cuRobo}, and toggle \texttt{cuRobo} between Python library imports and MCP tool calls.

\subsection{Closed-loop environment and verifier auditing}
\label{sec:rl_audit}

Off-the-shelf manipulation benchmarks (e.g., LIBERO~\citep{libero}) ship with binary verifiers, yet naive RLVR suffers from two sources of reward corruption: \emph{prompt--verifier gaps} that penalize valid solutions or reward degenerate shortcuts, and \emph{simulation physics defects} that break plausible motions. Because new exploits and edge cases surface as the policy improves, we audit environments and trajectories both before task admission and online during RL.

\textbf{Auditing tasks before RL training.}
Before admitting candidate tasks into the RL pool, we roll out the current policy and dispatch coding agents to inspect simulator setups and failure trajectories (\Cref{app:auditing}). Requiring \texttt{submit} to log a brief completion rationale lets us prioritize tasks with high \emph{believed-done} mismatch rates---where the agent judges the goal met from sensor evidence yet fails verification. Auditing agents disambiguate underspecified prompts against verifier logic (complemented by workspace-mounted read-only verifier criteria; both ablated in \Cref{sec:rl_sim}), tighten permissive verifiers, and patch simulator physics bugs.

\textbf{Online auditing during RL.}
Throughout RL, coding agents periodically inspect live rollouts to patch newly surfaced physics or verifier defects, refine \texttt{robot\_sdk} utilities, flag behavioral pathologies (such as repetition loops), and adjust task sampling weights (\Cref{app:online_refinement}).

\subsection{Asynchronous multi-turn RLVR}
\label{sec:rl_method}

\textbf{Asynchronous rollouts and adaptive task sampling.}
To avoid straggler bottlenecks on heavy-tailed agentic episodes, vLLM~\citep{vllm} workers generate rollouts asynchronously, lagging the learner by up to $4$ optimizer steps. Filtering out all-pass and all-fail groups, each update collects a batch $E = \bigcup_{g \in \mathcal{B}} E_g$ of $|\mathcal{B}|=64$ mixed-outcome groups ($G=8$ episodes per group, matched on task, harness, interface variant, and reasoning effort $b_g \in \{\texttt{low}, \texttt{medium}, \texttt{xhigh}\}$). To maximize the yield of informative groups, online auditing (\Cref{sec:rl_audit}) dynamically adjusts task sampling weights: down-weighting mastered tasks and up-weighting harder ones to keep active pass rates near $50\%\text{--}60\%$, while pausing $0\%$-pass tasks until cross-task transfer lifts them to $10\%\text{--}20\%$ (\Cref{app:online_refinement}).

\textbf{Reward shaping and turn-level credit assignment.}
For each episode $e \in E_g$, the audited verifier outputs $v_e \in \{0,1\}$ reflecting task completion and physical safety vetoes. Following DeepSeek-V4.1-Flash~\citep{deepseek_v41_flash}, we apply an effort-conditioned, pass-only length penalty---with multi-pass gating ($|P_g|\ge 2$ for $P_g = \{e' \in E_g : v_{e'}=1\}$), online group-median normalization, and channel-weighted token accounting---to curb verbosity without discouraging exploration on hard tasks:
\begin{equation}
\label{eq:rl_reward}
r_e = v_e\Bigl(1 - \mathbb{I}\!\bigl[|P_g|\ge 2\bigr]\min\!\bigl(0.10,\; k(b_g)\,T_{\mathrm{eff}}(e)/\bar{T}_g\bigr)\Bigr),
\end{equation}
where $k(b_g)$ halves with each higher effort tier, $T_{\mathrm{eff}}(e)$ weights user-facing content and compaction summaries $5\times$ relative to thinking and tool-call tokens ($1{:}1{:}5$), and $\bar{T}_g$ is the median $T_{\mathrm{eff}}$ across $P_g$ (constants in \Cref{app:rl_opt}). From $r_e$, we compute mean-centered group advantages $A_e = r_e - \frac{1}{G}\sum_{e'\in E_g} r_{e'}$~\citep{grpo,drgrpo}. Because episode-level rewards overlook localized pathologies---unclosed thinking blocks, special-tag leaks, repetition, or tool calls during compaction---even in passing trajectories, we adopt the sign-aware, mass-conserving segment rebalancing of MiMo-V2.6~\citep{mimo_v26} ($A_e \mapsto \tilde{A}_{e,t}$), zeroing positive advantages and amplifying negative ones ($\kappa=1.5$) on defective turns while rescaling clean tokens to preserve positive and negative advantage mass (\Cref{app:rl_opt}).

\textbf{Off-policy RL objective with score centering.}
Using $\tilde{A}_{e,t}$, we optimize an episode-length-normalized objective (without standard-deviation scaling, KL penalties, or entropy bonuses)~\citep{grpo,drgrpo} that pairs token-level truncated importance sampling (TIS) with score centering~\citep{score_centering}:
\begin{equation}
\label{eq:rl_master}
\mathcal{L}(\theta) = \frac{1}{|E|}\sum_{e \in E}\frac{1}{L_e}\sum_{t=1}^{N_e} m_{e,t}\,\tilde{A}_{e,t}
\Bigl[
-w_{e,t}(a_{e,t})\log p_\theta(a_{e,t}\mid s_{e,t})
+ \mathbb{E}_{v\sim q(\cdot\mid s_{e,t})}\!\bigl[w_{e,t}(v)\log p_\theta(v\mid s_{e,t})\bigr]
\Bigr],
\end{equation}
where $m_{e,t}\in\{0,1\}$ masks assistant tokens ($L_e=\sum_{t=1}^{N_e} m_{e,t}$), $p_\theta$ and $q$ denote the learner and stale rollout policies, and $w_{e,t}(v)=\mathrm{sg}\!\bigl(\min(p_\theta(v\mid s_{e,t})/q(v\mid s_{e,t}),\, C_{\mathrm{TIS}})\bigr)$ with $C_{\mathrm{TIS}}=2.0$. While TIS bounds off-policy variance, asymmetric truncation breaks $\mathbb{E}_{v\sim q}[w_{e,t}(v)\nabla_\theta \log p_\theta(v\mid s_{e,t})] = 0$, inducing reward-independent gradient drift; subtracting the TIS-weighted expectation in \Cref{eq:rl_master}---approximated over the top-$32$ tokens under $q$ with analytical tail-mass absorption (\Cref{app:rl_opt})---cancels this drift.

\textbf{Optimization and numerical stability.}
We train \texttt{Qwen3.8-27B} with FSDP2~\citep{fsdp} and Ulysses sequence parallelism~\citep{ulysses} ($\mathrm{SP}=8$) over FP32 master weights. To prevent rare-token second-moment spikes from destabilizing long-horizon updates, we follow MiniMax-M4~\citep{minimax_m4} and adopt two-group AdamW, setting $\epsilon=5\times 10^{-8}$ on embedding and LM-head parameters versus $10^{-8}$ on the trunk (hyperparameters in \Cref{app:rl_opt}, \Cref{tab:rl_setup}).

\section{Experiments}
\label{sec:rl_eval}

\subsection{Environment--policy co-evolution in RL}
\label{sec:rl_run}

While \Cref{sec:rl_method_all} presents our final recipe, the policy was trained in a single continuous $436$-step asynchronous run ($\sim 510\mathrm{K}$ trajectories) across three stages.

\textbf{Curriculum expansion and online auditing (Steps $0\text{--}280$).}
After reserving an initial OOD set across LIBERO~\citep{libero}, stationary-base RoboCasa~\citep{robocasa}, RoboTwin~2.0~\citep{robotwin2}, and RoboSuite~\citep{robosuite}, we started on $58$ tasks (including $3$ custom wiping tasks) across the five harnesses. Across Steps~$193\text{--}257$, we expanded the pool to $186$ tasks by rolling out the current checkpoint on unassigned candidates, verifying them via simulator and trajectory auditing (\Cref{sec:rl_audit}), excluding all-fail and all-pass tasks, and incrementally admitting the rest as audits cleared; candidates that never entered the pool joined the initial OOD set as our final in-suite OOD split. Throughout training, online auditing continued to patch newly surfaced defects and rebalance task sampling weights.

\textbf{Resolving decoding collapse via environment transparency (Steps $280\text{--}330$).}
Between Steps~$280$ and~$312$, \texttt{Qwen3.8-27B} suffered an exponential decoding collapse, with ``\texttt{??}'' frequency surging nearly $30\times$ ($8\text{--}13$ to $276\text{--}326$ per $10\mathrm{K}$ characters). Auditing traced this to environment opacity and overly restrictive sandbox permissions that trapped the agent in unexplainable failures. At Step~$313$, we rolled back to Step~$294$, relaxed sandbox permissions, and consolidated \texttt{robot\_sdk} for full non-privileged transparency (\Cref{sec:rl_agent}). Paired with episode-mean loss normalization, unscaled mean-centered group advantages, length penalties, and a larger vocabulary AdamW $\epsilon$ (\Cref{sec:rl_method}), the collapse did not recur, and ``\texttt{??}'' density decayed $\sim 15\times$ from peak to $22.2$ per $10\mathrm{K}$ characters by Step~$436$.

\textbf{Long-horizon pathologies and late-stage scaling (Steps $330\text{--}436$).}
As training shifted toward harder, longer-horizon tasks, online audits of multi-compaction rollouts surfaced three recurring issues: (i)~verbatim loops and duplicated headings; (ii)~unclosed thinking blocks, tag leaks, and tool calls during compaction; and (iii)~bloated summaries and verbose content. Pairing segment rebalancing and gated length penalties (\Cref{sec:rl_method}) with ongoing verifier and physics patches (\Cref{sec:rl_audit}) reduced undesirable model behaviors to near zero, sustaining steady scaling across held-out benchmarks through Step~$436$ (e.g., $68.0\%$ on LIBERO-10 and $82.2\%$ on LIBERO-Pro; \Cref{fig:rl_curves}a).

\subsection{Simulation evaluation and analysis}
\label{sec:rl_sim}

\begin{figure}[!htb]
\centering
\includegraphics[width=\linewidth]{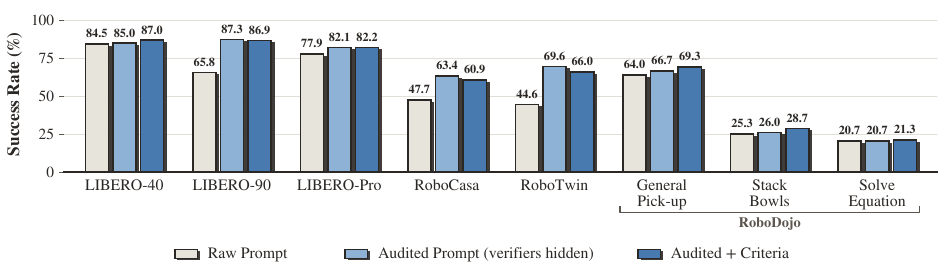}
\caption{\textbf{Prompt and verifier ablation across evaluated benchmarks.}
\emph{Audited Prompt} (verifiers hidden) captures nearly all of the gain over \emph{Raw Prompt} ($+11.5\,\mathrm{pp}$ overall across the paired multi-simulator suites, $68.2\% \to 79.7\%$), whereas exposing read-only verifier files (\emph{Audited + Criteria}) yields no further gain ($79.3\%$, $-0.5\,\mathrm{pp}$; full breakdown in \Cref{app:rl_ablation}).}
\label{fig:rl_ablation}
\end{figure}

\textbf{Evaluation protocol.}
We evaluate across $438$ tasks from our training simulators---the $183$ trained benchmark tasks, $55$ in-suite OOD tasks (\Cref{sec:rl_run}), and $200$ unseen tasks in LIBERO-Pro~\citep{pro}---plus zero-shot transfer to two unseen simulators: RoboDojo~\citep{robodojo} ($3$ tasks) and VLABench~\citep{vlabench} ($5$ official tracks $\times$ $10$ tasks, first $5$ official episodes each) (\Cref{app:rl_tasks}). We adopt \emph{Audited + Criteria} as our default protocol to bridge the potential prompt--verifier gap. \Cref{fig:rl_ablation} further ablates \emph{Raw Prompt} and \emph{Audited Prompt} without verifier files. Unless noted otherwise, scores average over $5$ fixed seeds per task across all five harnesses at \texttt{medium} effort ($250\mathrm{K}$ output-token cap).

\begin{table}[!htb]
\centering\footnotesize
\renewcommand{\arraystretch}{1.12}
\setlength{\tabcolsep}{2.5pt}
\caption{Simulation success rates across standard suites and unseen benchmarks (LIBERO-Pro, RoboDojo, and VLABench).}
\label{tab:rl}
\begin{tabular*}{\linewidth}{@{\extracolsep{\fill}}lcccccccc@{}}
\toprule
& \multicolumn{3}{c}{Standard suites} & \multicolumn{5}{c}{Unseen benchmarks} \\
\cmidrule(lr){2-4}\cmidrule(l){5-9}
& & & & & \multicolumn{3}{c}{RoboDojo} & \\
\cmidrule(lr){6-8}
Model & LIBERO & RoboCasa & RoboTwin & LIBERO-Pro & General Pick-up & Stack Bowls & Solve Equation & VLABench \\
\midrule
\texttt{Qwen Base}
  & 9.7\%
  & 8.2\%
  & 14.5\%
  & 8.8\%
  & 26.7\%
  & 0.0\%
  & 0.0\%
  & 24.0\% \\
PEAR~\citep{pear}
  & 72.0\%
  & 25.1\%
  & 17.2\%
  & 61.5\%
  & 39.9\%
  & 0.7\%
  & 12.2\%
  & 17.2\% \\
Neso-27B~\citep{neso}
  & 26.5\%
  & 28.9\%
  & 10.8\%
  & 23.9\%
  & 60.0\%
  & 4.0\%
  & 11.3\%
  & 3.6\% \\
\midrule
\textbf{\etaRLb{} (Ours)}
  & \textbf{87.0\%}
  & \textbf{60.9\%}
  & \textbf{66.0\%}
  & \textbf{82.2\%}
  & \textbf{69.3\%}
  & \textbf{28.7\%}
  & \textbf{21.3\%}
  & \textbf{76.0\%} \\
\bottomrule
\end{tabular*}
\par\smallskip
\begin{minipage}{\linewidth}\footnotesize
Suite sizes: LIBERO ($40$), RoboCasa ($47$), RoboTwin~2.0 ($50$), LIBERO-Pro ($200$), RoboDojo ($3$), and VLABench ($50$). PEAR and Neso-27B run in their train-native harnesses under matched $5$-seed, $250\mathrm{K}$-token budgets (\texttt{Qwen3.8-27B} RoboDojo from~\citep{neso}; full protocols in \Cref{app:rl_ablation}).
\end{minipage}
\end{table}

\textbf{Benchmark performance and unseen-simulator transfer.}
Demonstration-free RL lifts \texttt{Qwen3.8-27B} from $11.2\%$ to $79.3\%$ across the $438$-task multi-bench suite and outperforms every baseline in \Cref{tab:rl}. Beyond clear gains over PEAR~\citep{pear} on LIBERO~\citep{libero} ($87.0\%$ vs.\ $72.0\%$) and unseen LIBERO-Pro ($82.2\%$ vs.\ $61.5\%$), \etaRL{} more than doubles the strongest baseline on RoboCasa~\citep{robocasa} ($60.9\%$ vs.\ $28.9\%$) and bimanual RoboTwin~2.0~\citep{robotwin2} ($66.0\%$ vs.\ $17.2\%$). Zero-shot transfer to unseen simulators is similarly strong, leading all three RoboDojo tasks and reaching $76.0\%$ on VLABench (vs.\ $\le 24.0\%$ for all baselines). Even under \emph{Raw Prompt} without verifier files, \etaRL{} still surpasses every baseline across all benchmarks (\Cref{fig:rl_ablation}).

\begin{figure}[!htb]
\centering
\includegraphics[width=\linewidth]{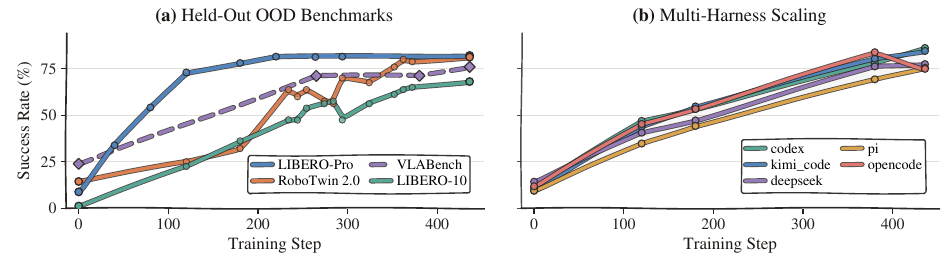}
\caption{\textbf{OOD generalization and multi-harness RL scaling.}
\textbf{(a)}~Held-out benchmark progression strictly isolated from the RL training task pool ($10$-task pre-expansion holdout for RoboTwin~2.0 and zero-shot unseen-simulator VLABench, dashed; split details in \Cref{app:rl_tasks}).
\textbf{(b)}~Scaling across all five open-source coding harnesses on the full evaluation suite (all trained and in-simulator OOD tasks).}
\label{fig:rl_curves}
\end{figure}

\textbf{OOD generalization and multi-harness scaling.}
OOD performance rises steadily over training across held-out benchmarks (\Cref{fig:rl_curves}a). Within the training simulators, dual-arm RoboTwin~2.0 transfers at parity with trained tasks ($67.1\%$ on $17$ OOD vs.\ $65.5\%$ on $33$ trained), and RoboCasa reaches $47.7\%$ on $13$ OOD tasks vs.\ $65.9\%$ on $34$ trained---a difference reflecting selection difficulty, as curriculum filtering left initially zero-pass tasks in the OOD split (\Cref{sec:rl_run}). Meanwhile, all five coding harnesses improve substantially by $+63.1$ to $+75.1\,\mathrm{pp}$ on the full evaluation suite (\Cref{fig:rl_curves}b; with $<2.5\,\mathrm{pp}$ spread across $510\mathrm{K}$ randomly paired training rollouts), indicating no overfitting to any single harness.

\textbf{Prompt and verifier ablations.}
Across $438$ strictly paired tasks (\Cref{fig:rl_ablation}; \Cref{app:rl_ablation}), \emph{Audited + Criteria} performs on par with \emph{Audited Prompt} ($-0.5\,\mathrm{pp}$), whereas reverting from \emph{Audited Prompt} to \emph{Raw Prompt} drops overall pass rate by $11.5\,\mathrm{pp}$ ($79.7\% \to 68.2\%$). Losses are minimal on LIBERO-40 and LIBERO-Pro and concentrated in underspecified suites (LIBERO-90, RoboTwin~2.0, and RoboCasa, as well as RoboSuite in \Cref{app:rl_ablation}). Because we do not artificially separate prompt auditing from verifier conditions, \emph{Audited Prompt} naturally overlaps with the verifier files---explaining their near-parity and showing that resolving goal ambiguity is what drives the gain. Indeed, auditing $49$ prompt-sensitive tasks attributes $85.7\%$ of these gaps to missing physical conventions or thresholds, with $85.0\%$ of failures ending in \emph{believed-done} submissions.

\textbf{Emergent tool specialization and failure modes.}
Across logged evaluation traces (\Cref{app:rl_opt}), the policy adapts its tool and controller choices to task physics: invoking collision-free motion planning in nearly all dual-arm RoboTwin~2.0 episodes ($99.1\%$, vs.\ $13.5\%$ controller tuning), while frequently using controller tuning ($76.8\%$) and geometry utilities ($63.3\%$) on contact-rich RoboCasa tasks. Execution traces also reveal adaptive recovery strategies, such as compliant force switching and reachability-driven replanning (e.g., the $100\,\mathrm{Hz}$ self-debugging recovery in \Cref{fig:rl_case9}). Among remaining failures, $68.3\%$ exhaust the $250\mathrm{K}$-token budget, mostly on centimeter-scale targets (e.g., small levers) where depth noise triggers repeated contact retries and re-exploration. These cases point toward closed-loop wrist visual servoing and stronger long-horizon state tracking as key next steps.

\textbf{Retaining and improving general capabilities.}
Embodied RL improves over \texttt{Qwen Base} across all seven general multimodal and coding benchmarks (\Cref{tab:rl_qa}), lifting the average from $74.17\%$ to $75.44\%$ ($+1.26\,\mathrm{pp}$) with the largest gains on spatial suites (ERQA $+2.75\,\mathrm{pp}$, BLINK $+2.00\,\mathrm{pp}$, 3DSRBench $+1.83\,\mathrm{pp}$) alongside LiveCodeBench~v6 ($+0.47\,\mathrm{pp}$).

\begin{table}[ht]
\centering\footnotesize
\caption{General spatial, visual, and coding benchmarks ($17{,}046$ samples): \texttt{Qwen Base} vs.\ \etaRL.}
\label{tab:rl_qa}
\setlength{\tabcolsep}{6pt}
\begin{tabular*}{\linewidth}{@{\extracolsep{\fill}}lrrcc@{}}
\toprule
Benchmark (Metric) & Samples & \texttt{Qwen Base} (\%) & \etaRL{} (\%) & $\Delta$ (pp) \\
\midrule
ERQA~\citep{erqa} (acc) & 400 & 64.50 & \textbf{67.25} & $+2.75$ \\
RealWorldQA~\citep{realworldqa} (acc) & 765 & 82.75 & \textbf{83.40} & $+0.65$ \\
VSI-Bench~\citep{vsibench} (8-cat macro) & 5,130 & 54.36 & \textbf{55.41} & $+1.05$ \\
3DSRBench~\citep{srbench3d} (Circular) & 5,157 & 68.11 & \textbf{69.94} & $+1.83$ \\
CV-Bench~\citep{cvbench} (acc) & 2,638 & 90.98 & \textbf{91.08} & $+0.10$ \\
BLINK~\citep{blink} (acc) & 1,901 & 79.54 & \textbf{81.54} & $+2.00$ \\
LiveCodeBench~v6~\citep{livecodebench} (\texttt{pass@1}) & 1,055 & 78.96 & \textbf{79.43} & $+0.47$ \\
\midrule
7-Bench Mean & 17,046 & 74.17 & \textbf{75.44} & \textbf{+1.26} \\
\bottomrule
\end{tabular*}
\par\smallskip
\begin{minipage}{\linewidth}\footnotesize
\emph{7-Bench Mean} is the unweighted arithmetic average across the seven benchmarks ($\Delta$ computed before rounding).
\end{minipage}
\end{table}

\subsection{Real-world evaluation}
\label{sec:rl_real}
We deploy the final \etaRL{} checkpoint on two physical platforms, a Franka arm and a dual-arm AgileX PiPER, without any real-robot training data or fine-tuning. On both platforms, each task is evaluated over 10 trials per model, and a trial counts as a success only when a human operator confirms the final state of the scene. \Cref{fig:rl_real} summarizes the quantitative benchmarks across both platforms, and \Cref{fig:rl_real_demos} highlights four additional open-ended zero-shot demonstrations on Franka.

\definecolor{wCobalt}{HTML}{4C7EB5}
\definecolor{wCobaltD}{HTML}{265184}
\definecolor{wInk}{HTML}{2B2724}
\definecolor{wMute}{HTML}{635C54}
\definecolor{wLine}{HTML}{D4CEC4}
\definecolor{wGrid}{HTML}{E7E3DB}
\definecolor{wTint}{HTML}{FAF8F4}
\definecolor{wBase}{HTML}{DDD9D0}
\definecolor{wBaseTxt}{HTML}{746D65}
\definecolor{wOpenC}{HTML}{A45222}
\providecommand{\wF}[1]{\rmfamily\fontsize{#1}{1.2\dimexpr#1pt\relax}\selectfont}
\begin{figure}[!ht]
\centering
\resizebox{\linewidth}{!}{%
\begin{tikzpicture}[x=1cm,y=1cm,inner sep=0pt,text=wInk,font=\wF{6.8}]
\newcommand{\rShot}[3]{\begin{scope}\clip[rounded corners=2.5pt] (#1,#2) rectangle ++(2.32,1.37);
  \node at (#1+1.16,#2+0.685) {#3};\end{scope}
  \draw[wLine,line width=0.55pt,rounded corners=2.5pt] (#1,#2) rectangle ++(2.32,1.37);}
\newcommand{\rBar}[5]{
  \ifnum#4>0\relax
    \draw[fill=#2,draw=wInk,line width=0.42pt,rounded corners=0.8pt] (#1,0.62) rectangle ++(0.36,#4*0.0156);
  \fi
  \node[anchor=base,text=#3,font=\wF{7.0}\bfseries] at (#1+0.18,0.69+#4*0.0156) {#5};}
\foreach \X/\T/\U in {0/Franka/{},8.09/{Dual-arm PiPER}/{Unseen embodiment}}{
  \begin{scope}[xshift=\X cm]
  \draw[rounded corners=5pt,line width=0.55pt,fill=wTint,draw=wLine] (0,0) rectangle (7.91,8.42);
  \node[anchor=base west,text=wInk,font=\wF{9.4}\bfseries] at (0.20,8.06) {\T\hspace{0.18cm}{\wF{7.1}\itshape\mdseries\color{wCobaltD}\U}};
  \draw[fill=white,draw=wLine,line width=0.5pt,rounded corners=3pt] (0.12,0.12) rectangle (7.79,2.88);
  \node[anchor=base west,text=wInk,font=\wF{7.1}\bfseries] at (0.24,2.62) {Success rate (\%)};
  \foreach \y/\l in {0.62/0,1.40/50,2.18/100}{
    \draw[wGrid,line width=0.45pt] (0.60,\y) -- (7.68,\y);
    \node[anchor=base east,text=wMute,font=\wF{5.6}] at (0.53,\y-0.06) {\l};}
  \draw[fill=wBase,draw=wInk,line width=0.4pt] (4.88,2.615) rectangle ++(0.20,0.12);
  \node[anchor=base west,text=wInk,font=\wF{6.4}] at (5.15,2.61) {Qwen Base};
  \draw[fill=wCobalt,draw=wInk,line width=0.4pt] (6.52,2.615) rectangle ++(0.20,0.12);
  \node[anchor=base west,text=wCobaltD,font=\wF{6.4}\bfseries] at (6.79,2.61) {\etaRLb};
  \end{scope}}
\node[anchor=base,text=wInk,font=\wF{7.1}\bfseries] at (0.20+1.16,7.62) {Clean table};
\rShot{0.20}{6.08}{\includegraphics[width=2.34cm]{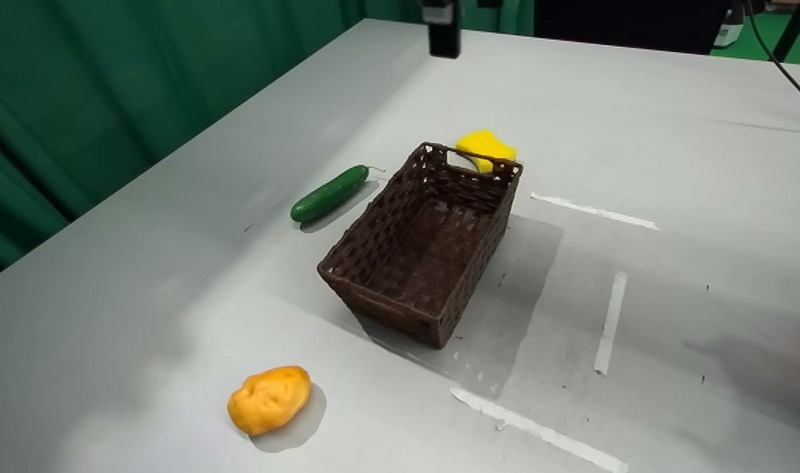}}
\rShot{0.20}{4.61}{\includegraphics[width=2.34cm]{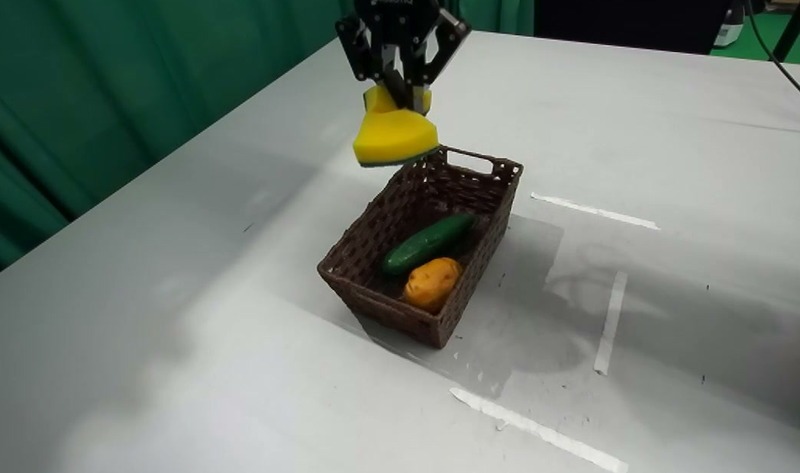}}
\rShot{0.20}{3.14}{\includegraphics[width=2.34cm]{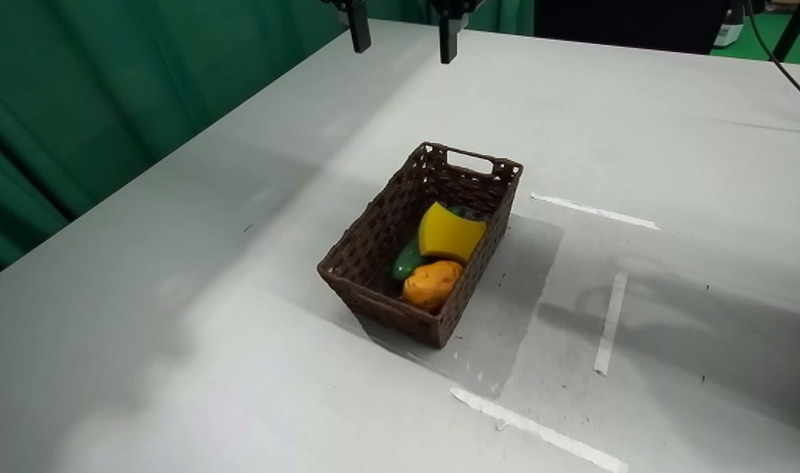}}
\node[anchor=base,text=wInk,font=\wF{7.1}\bfseries] at (2.795+1.16,7.62) {Stack plates};
\rShot{2.795}{6.08}{\includegraphics[width=2.34cm]{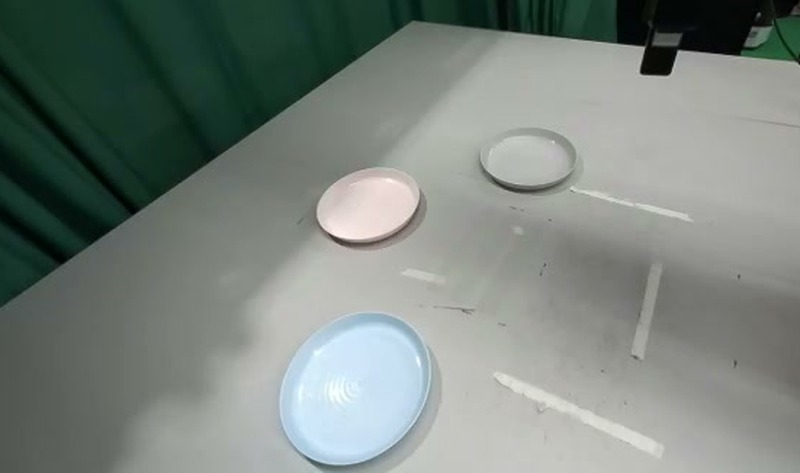}}
\rShot{2.795}{4.61}{\includegraphics[width=2.34cm]{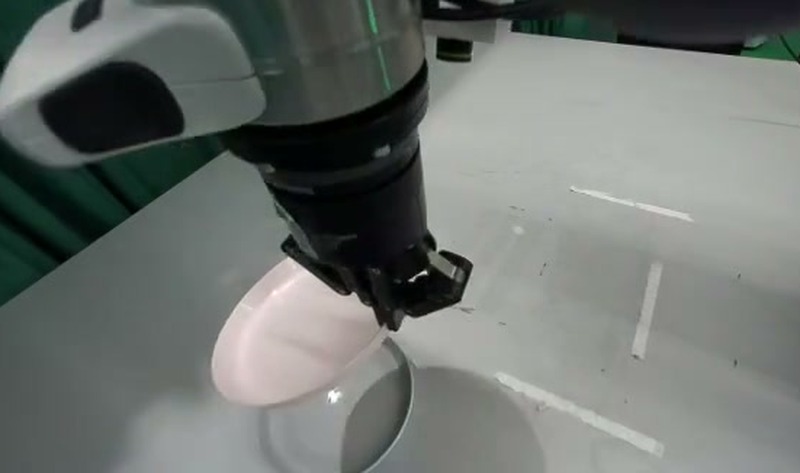}}
\rShot{2.795}{3.14}{\includegraphics[width=2.34cm]{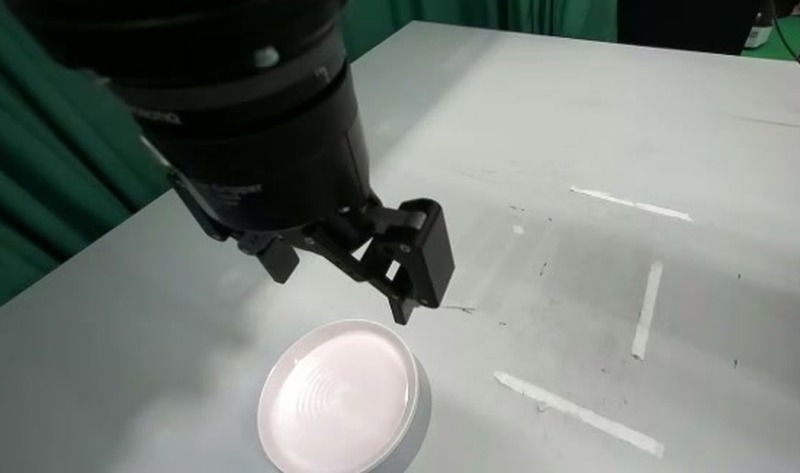}}
\node[anchor=base,text=wInk,font=\wF{7.1}\bfseries] at (5.39+1.16,7.62) {Slot insertion};
\rShot{5.39}{6.08}{\includegraphics[width=2.34cm]{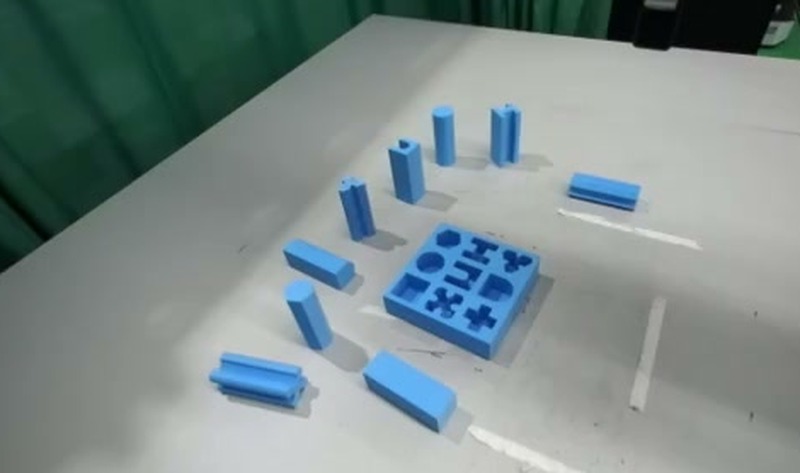}}
\rShot{5.39}{4.61}{\includegraphics[width=2.34cm]{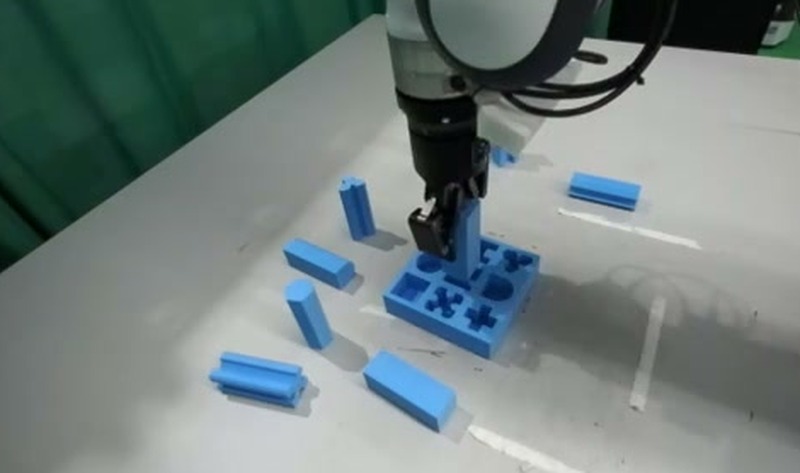}}
\rShot{5.39}{3.14}{\includegraphics[width=2.34cm]{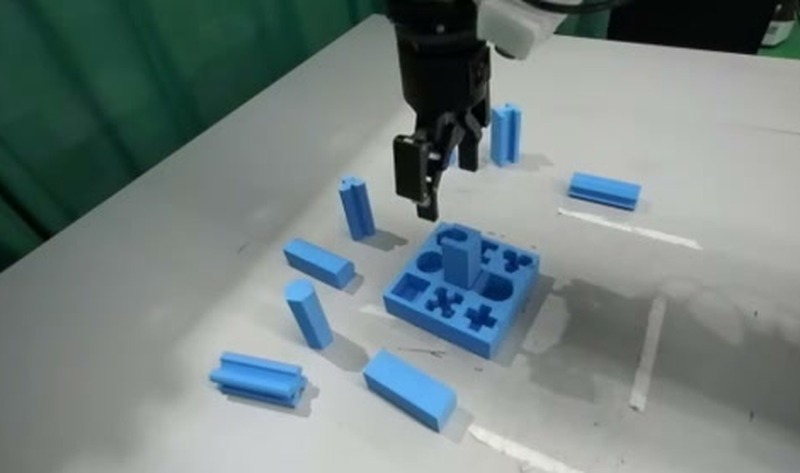}}
\foreach \y/\n in {6.08/Start,4.61/Action,3.14/Result}
  \node[anchor=south west,fill=wTint,fill opacity=0.88,text opacity=1,text=wInk,inner sep=1.6pt,rounded corners=1.2pt,font=\wF{5.5}\bfseries] at (0.26,\y+0.06) {\n};
\rBar{0.90}{wBase}{wBaseTxt}{40}{40\%}\rBar{1.46}{wCobalt}{wCobaltD}{100}{100\%}
\node[anchor=base,text=wInk,font=\wF{6.4}] at (1.36,0.34) {Clean table};
\rBar{3.495}{wBase}{wBaseTxt}{0}{0\%}\rBar{4.055}{wCobalt}{wCobaltD}{100}{100\%}
\node[anchor=base,text=wInk,font=\wF{6.4}] at (3.955,0.34) {Stack plates};
\rBar{6.09}{wBase}{wBaseTxt}{0}{0\%}\rBar{6.65}{wCobalt}{wCobaltD}{60}{60\%}
\node[anchor=base,text=wInk,font=\wF{6.4}] at (6.55,0.34) {Slot insertion};
\draw[wInk,line width=0.55pt] (0.60,0.62) -- (7.68,0.62);
\begin{scope}[xshift=8.09cm]
\node[anchor=base,text=wInk,font=\wF{7.1}\bfseries] at (0.20+1.16,7.62) {Pick and place};
\rShot{0.20}{6.08}{\includegraphics[width=2.34cm]{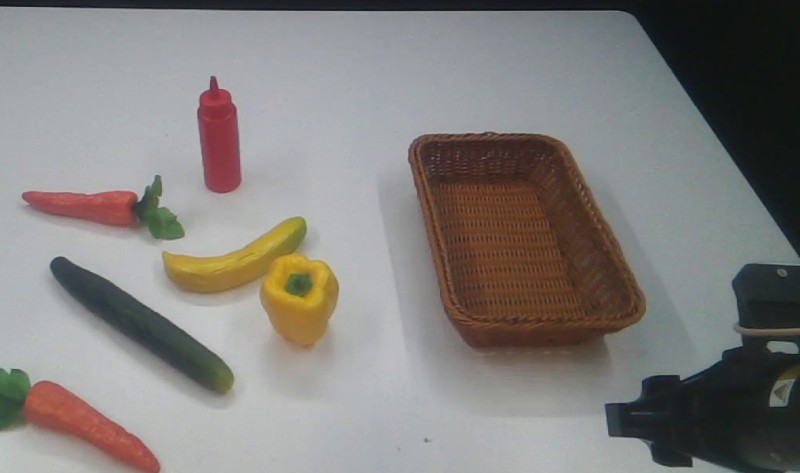}}
\rShot{0.20}{4.61}{\includegraphics[width=2.34cm]{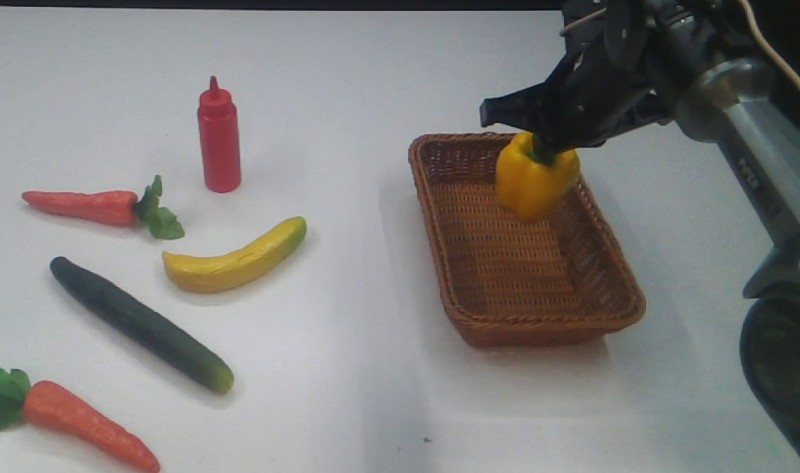}}
\rShot{0.20}{3.14}{\includegraphics[width=2.34cm]{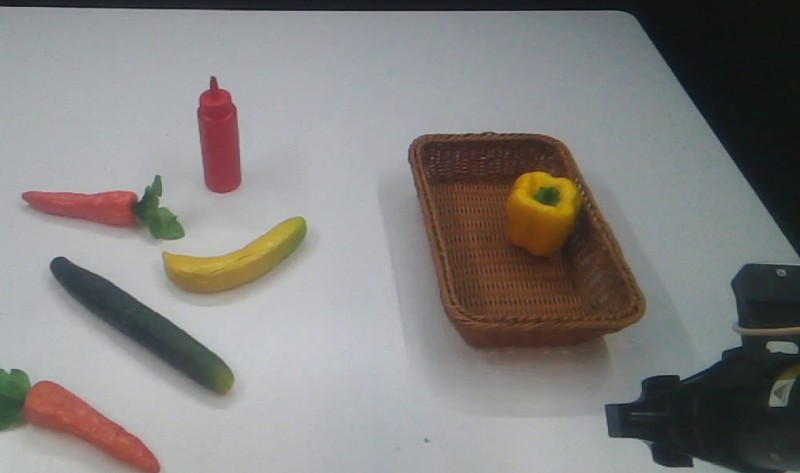}}
\node[anchor=base,text=wInk,font=\wF{7.1}\bfseries] at (2.795+1.16,7.62) {Tower of Hanoi};
\rShot{2.795}{6.08}{\includegraphics[width=2.34cm]{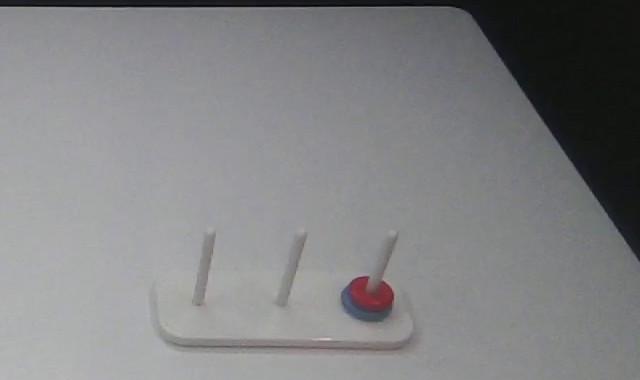}}
\rShot{2.795}{4.61}{\includegraphics[width=2.34cm]{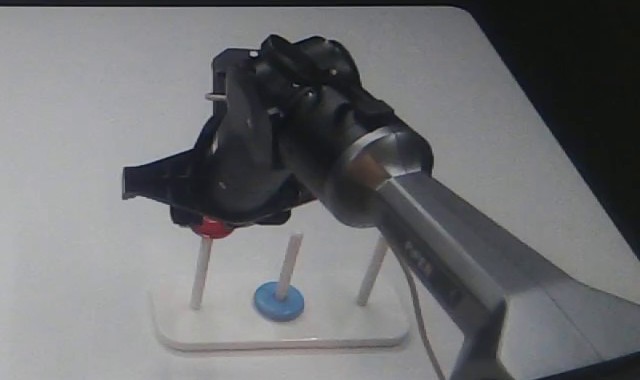}}
\rShot{2.795}{3.14}{\includegraphics[width=2.34cm]{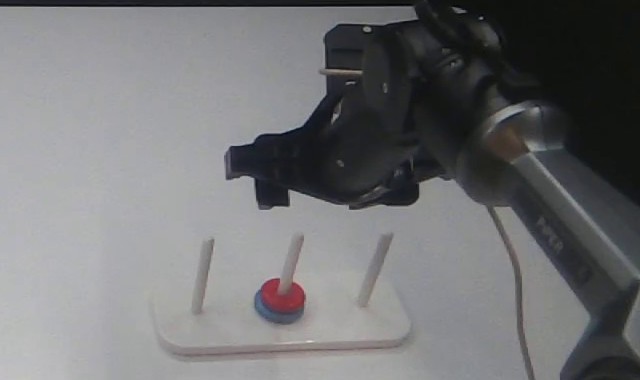}}
\node[anchor=base,text=wInk,font=\wF{7.1}\bfseries] at (5.39+1.16,7.62) {Bottle uncapping};
\rShot{5.39}{6.08}{\includegraphics[width=2.34cm]{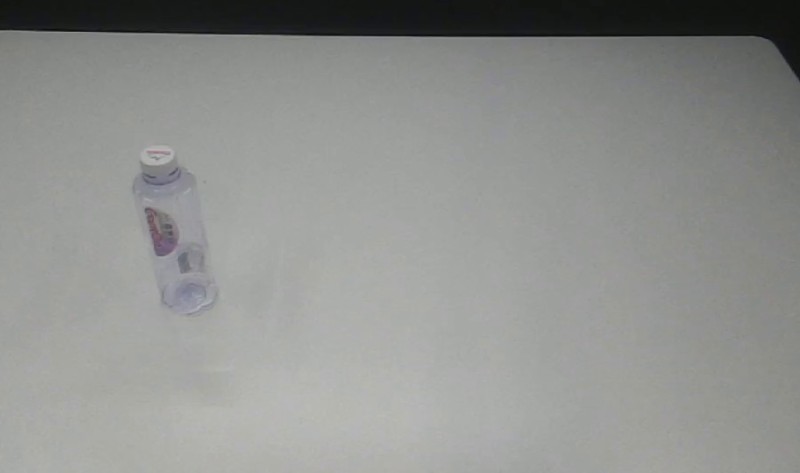}}
\rShot{5.39}{4.61}{\includegraphics[width=2.34cm]{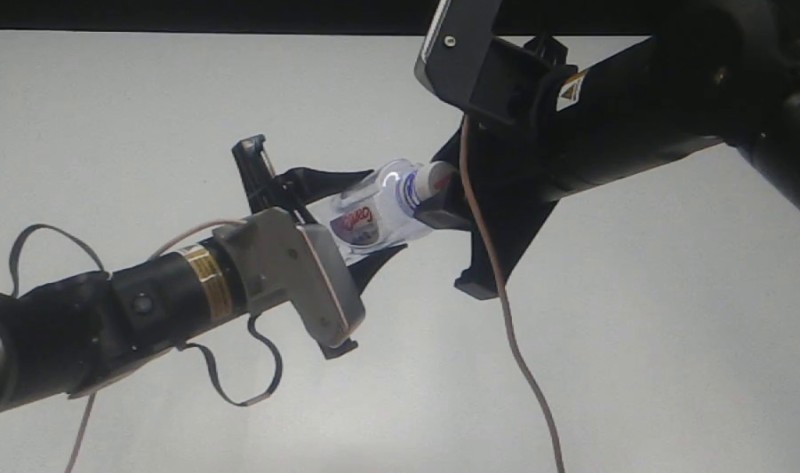}}
\rShot{5.39}{3.14}{\includegraphics[width=2.34cm]{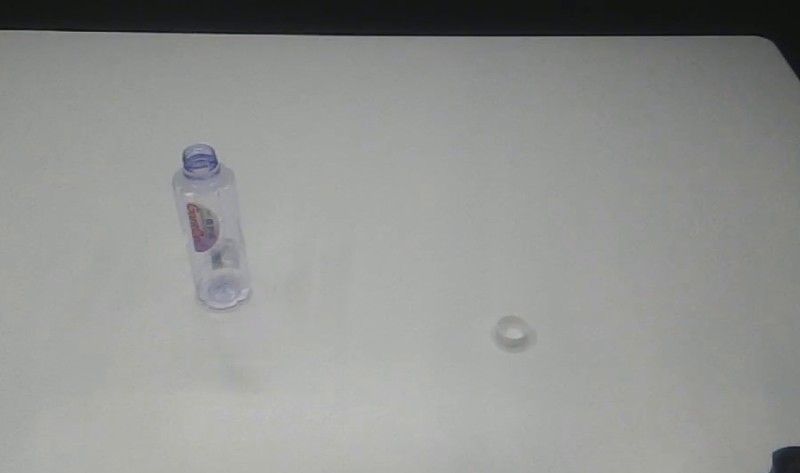}}
\foreach \y/\n in {6.08/Start,4.61/Action,3.14/Result}
  \node[anchor=south west,fill=wTint,fill opacity=0.88,text opacity=1,text=wInk,inner sep=1.6pt,rounded corners=1.2pt,font=\wF{5.5}\bfseries] at (0.26,\y+0.06) {\n};
\rBar{0.90}{wBase}{wBaseTxt}{60}{60\%}\rBar{1.46}{wCobalt}{wCobaltD}{70}{70\%}
\node[anchor=base,text=wInk,font=\wF{6.4}] at (1.36,0.34) {Pick and place};
\rBar{3.495}{wBase}{wBaseTxt}{0}{0\%}\rBar{4.055}{wCobalt}{wCobaltD}{20}{20\%}
\node[anchor=base,text=wInk,font=\wF{6.4}] at (3.955,0.34) {Two rings};
\rBar{6.09}{wBase}{wBaseTxt}{0}{0\%}\rBar{6.65}{wCobalt}{wCobaltD}{20}{20\%}
\node[anchor=base,text=wInk,font=\wF{6.4}] at (6.55,0.34) {Bottle uncapping};
\draw[wInk,line width=0.55pt] (0.60,0.62) -- (7.68,0.62);
\end{scope}
\end{tikzpicture}}
\caption{\textbf{Real-world results on two platforms.} Top: start, action, and result of one successful \etaRL{} trial per task (two rings for the Tower of Hanoi). Bottom: success rates of \texttt{Qwen Base} and \etaRL{} over 10 trials per task.}
\label{fig:rl_real}
\end{figure}

\subsubsection{Franka}
\label{sec:rl_real_franka}
\textbf{Setup.}
We deploy \etaRL{} on a single 7-DoF Franka arm equipped with a Robotiq 2F parallel gripper over a tabletop workspace. Three calibrated RGB-D cameras provide synchronized views: a fixed external overhead-front camera, a wrist-mounted camera on the flange, and a fixed auxiliary side camera. \etaRL{} runs in the \texttt{pi} harness with the \texttt{observe}, \texttt{execute}, and \texttt{submit} tools and a sandboxed Python workspace, commanding Cartesian end-effector poses and gripper open/close states within a $250\mathrm{K}$ output-token cap per trial and no real-robot fine-tuning.

\textbf{Tasks.}
\begin{itemize}
    \setlength{\itemsep}{1pt}\setlength{\parskip}{0pt}\setlength{\topsep}{2pt}
    \item \emph{Clean table:} pick three scattered tabletop objects around a woven basket and place all three into the basket.
    \item \emph{Stack plates:} pick and nest three shallow circular plates (blue, pink, and gray) scattered across the table into a single stack.
    \item \emph{Slot insertion:} pick a shaped block from around a shape-sorting board, match its cross-section to the corresponding cutout, and insert it into the slot.
\end{itemize}

\textbf{Results.}
Both models are evaluated over 10 trials per task under the same setup and prompt. \etaRL{} achieves 100\% on clean table, 100\% on stack plates, and 60\% on slot insertion (86.7\% overall). Under the same conditions, \texttt{Qwen Base} reaches 40\% on clean table and 0\% on both stack plates and slot insertion (13.3\% overall).

\textbf{Behavior and failure modes.}
On clean table, the wide basket opening leaves generous placement margin, allowing \texttt{Qwen Base} to succeed in 40\% of trials once it grasps an object. When tasks demand geometric estimation or tight alignment, however, \texttt{Qwen Base} breaks down completely: in stack plates it produces gross geometric calculation bugs in code (for example estimating plate radii above $10\,\mathrm{m}$), and when it does lift a target it drops or releases it off-center before giving up. In contrast, \etaRL{} executes all multi-object clean-table and plate-stacking sequences cleanly, and handles most shape-matching insertions; its remaining failures on slot insertion stem from tight clearance misalignment or attempting to insert a block into a non-matching cutout.

\definecolor{wCobaltD}{HTML}{265184}
\definecolor{wInk}{HTML}{2B2724}
\definecolor{wMute}{HTML}{635C54}
\definecolor{wLine}{HTML}{D4CEC4}
\definecolor{wTint}{HTML}{FAF8F4}
\providecommand{\wF}[1]{\rmfamily\fontsize{#1}{1.2\dimexpr#1pt\relax}\selectfont}
\begin{figure}[!t]
\centering
\resizebox{\linewidth}{!}{%
\begin{tikzpicture}[x=1cm,y=1cm,inner sep=0pt,text=wInk,font=\wF{6.8}]
\newcommand{\dShot}[4]{
  \begin{scope}
    \clip[rounded corners=2.5pt] (#1,#2) rectangle ++(3.62,2.17);
    \node at (#1+1.81,#2+1.085) {#3};
  \end{scope}
  \draw[wLine,line width=0.55pt,rounded corners=2.5pt] (#1,#2) rectangle ++(3.62,2.17);
  \node[anchor=base,text=wInk,font=\wF{6.4}] at (#1+1.81,#2-0.25) {#4};
}

\draw[rounded corners=4.5pt,line width=0.55pt,fill=wTint,draw=wLine] (0,9.18) rectangle (16.00,12.08);
\node[anchor=base west,text=wInk,font=\wF{8.0}\bfseries] at (0.22,11.79) {(a) Five-cup pyramid};
\node[anchor=base east,text=wMute,font=\wF{6.5}\itshape] at (15.78,11.79) {Multi-step geometric alignment \& two-tier stacking};
\dShot{0.22}{9.54}{\includegraphics[width=3.65cm]{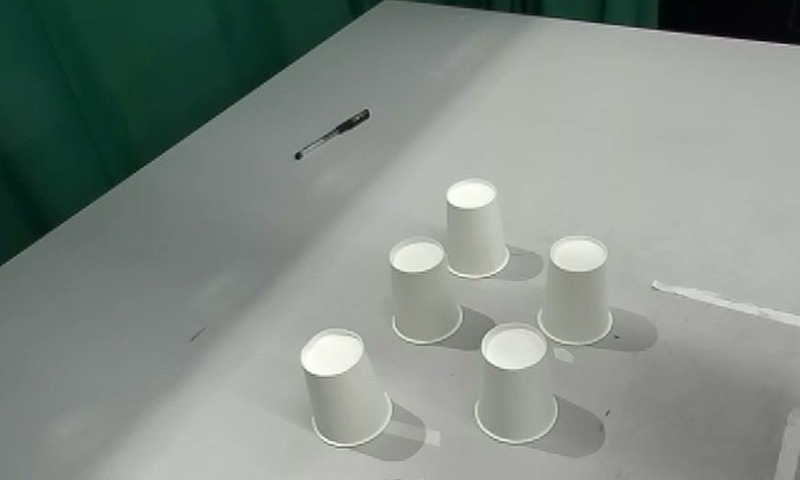}}{1.\ Initial five inverted cups}
\dShot{4.20}{9.54}{\includegraphics[width=3.65cm]{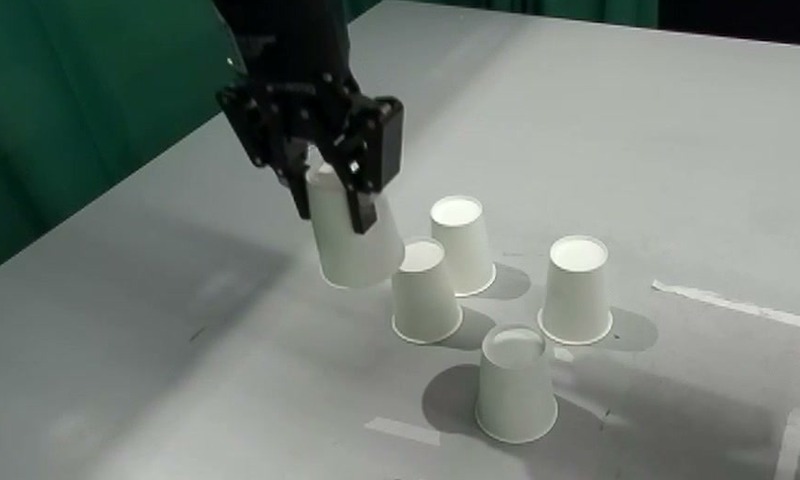}}{2.\ Align three-cup base row}
\dShot{8.18}{9.54}{\includegraphics[width=3.65cm]{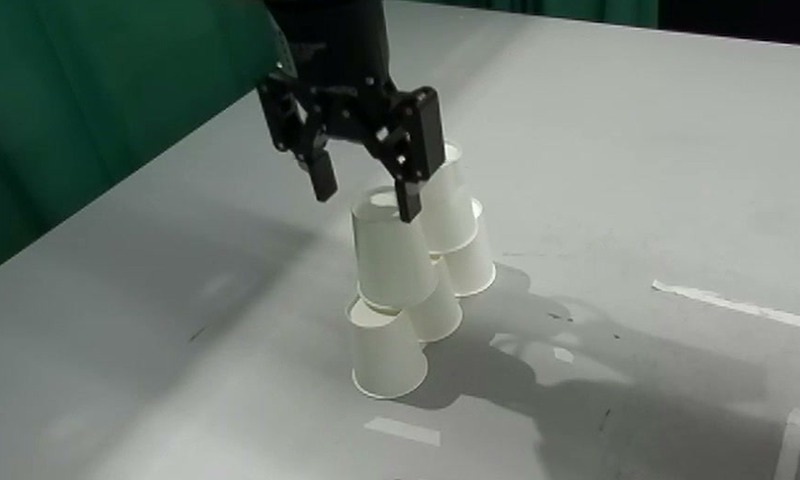}}{3.\ Bridge upper-tier cups}
\dShot{12.16}{9.54}{\includegraphics[width=3.65cm]{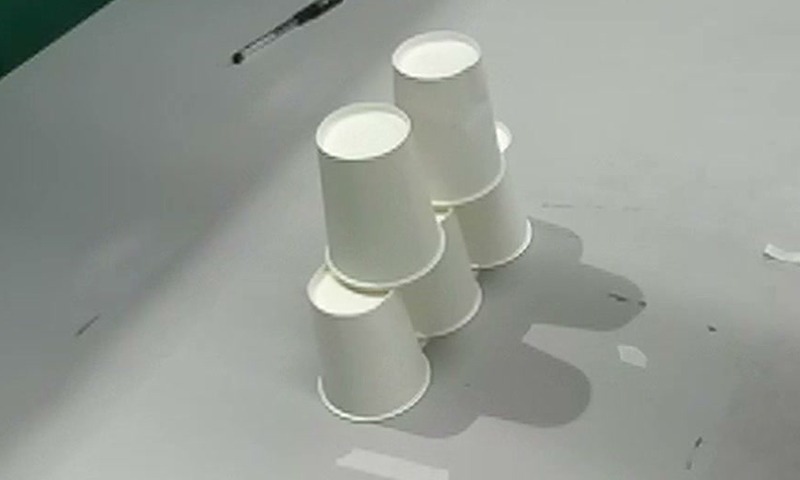}}{4.\ Five-cup pyramid complete}
\foreach \ax in {4.02,8.00,11.98}{\node[text=wMute,font=\wF{7.6}] at (\ax,10.62) {$\rightarrow$};}

\draw[rounded corners=4.5pt,line width=0.55pt,fill=wTint,draw=wLine] (0,6.12) rectangle (16.00,9.02);
\node[anchor=base west,text=wInk,font=\wF{8.0}\bfseries] at (0.22,8.73) {(b) Hidden-block search \& cup-stack cleanup};
\node[anchor=base east,text=wMute,font=\wF{6.5}\itshape] at (15.78,8.73) {Active search, cup nesting, and fall-recovery re-grasp};
\dShot{0.22}{6.48}{\includegraphics[width=3.65cm]{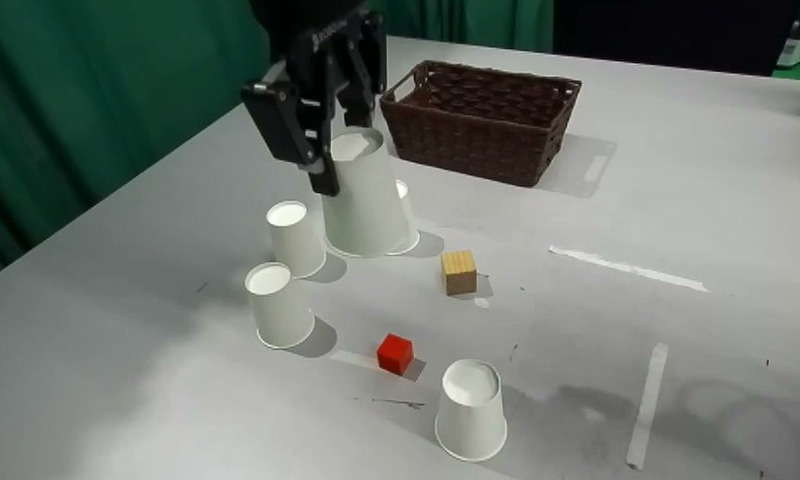}}{1.\ Lift cup to reveal red block}
\dShot{4.20}{6.48}{\includegraphics[width=3.65cm]{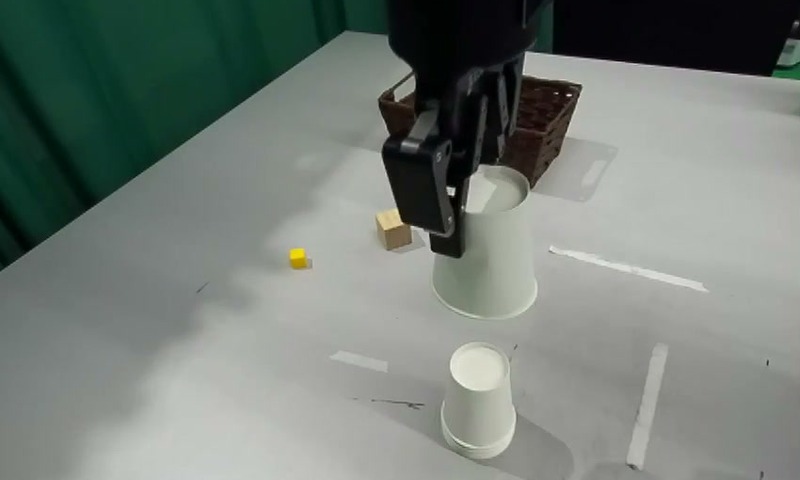}}{2.\ Place block \& nest four cups}
\dShot{8.18}{6.48}{\includegraphics[width=3.65cm]{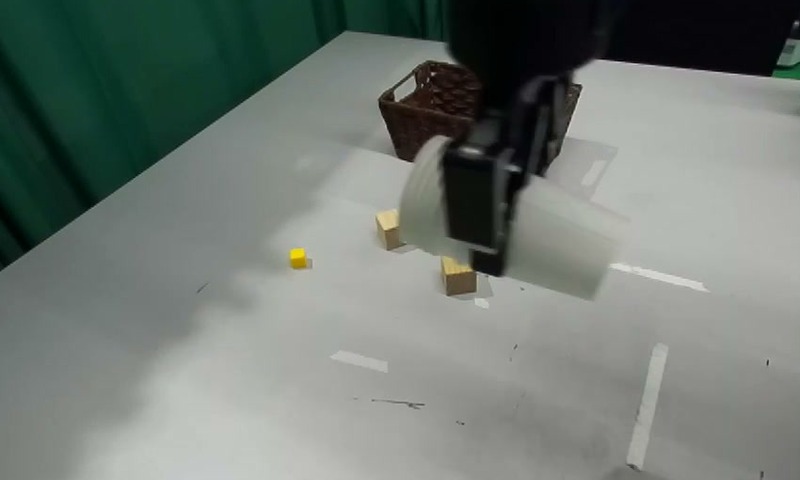}}{3.\ Side re-grasp after stack tips}
\dShot{12.16}{6.48}{\includegraphics[width=3.65cm]{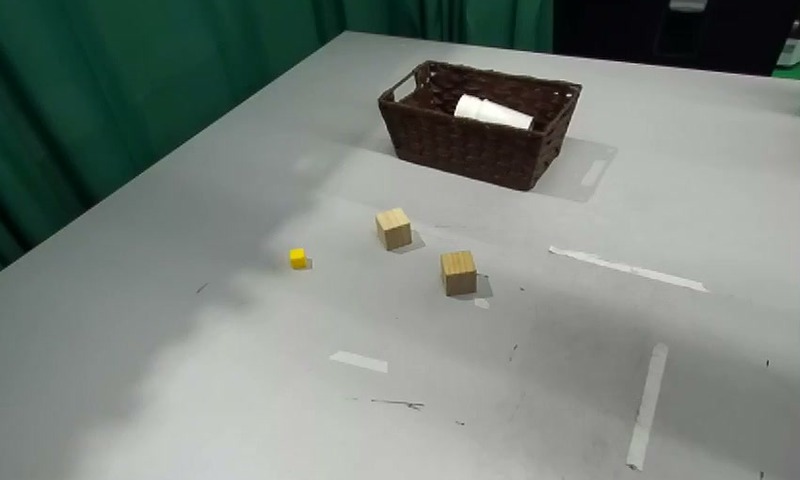}}{4.\ Red block \& stack in basket}
\foreach \ax in {4.02,8.00,11.98}{\node[text=wMute,font=\wF{7.6}] at (\ax,7.56) {$\rightarrow$};}

\draw[rounded corners=4.5pt,line width=0.55pt,fill=wTint,draw=wLine] (0,3.06) rectangle (16.00,5.96);
\node[anchor=base west,text=wInk,font=\wF{8.0}\bfseries] at (0.22,5.67) {(c) Reference-image sketching (\etaRLb{} mascot)};
\node[anchor=base east,text=wMute,font=\wF{6.5}\itshape] at (15.78,5.67) {Digital line art $\to$ closed-loop marker trajectories};
\dShot{0.22}{3.42}{\includegraphics[width=3.65cm]{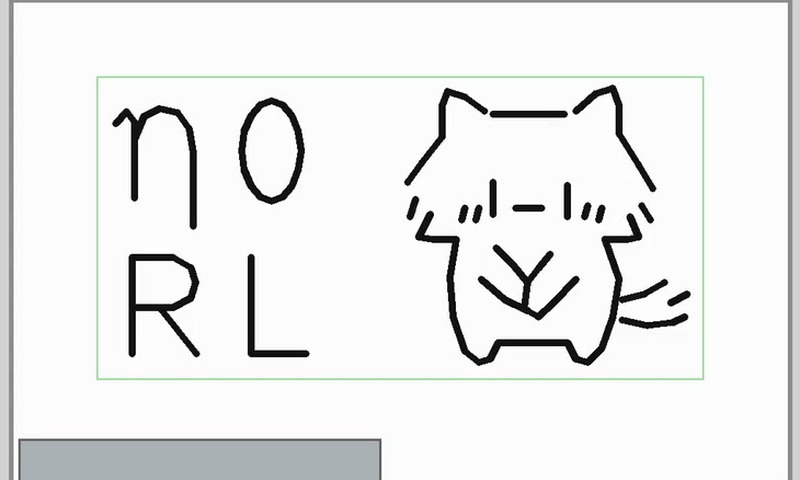}}{1.\ Digital reference image}
\dShot{4.20}{3.42}{\includegraphics[width=3.65cm]{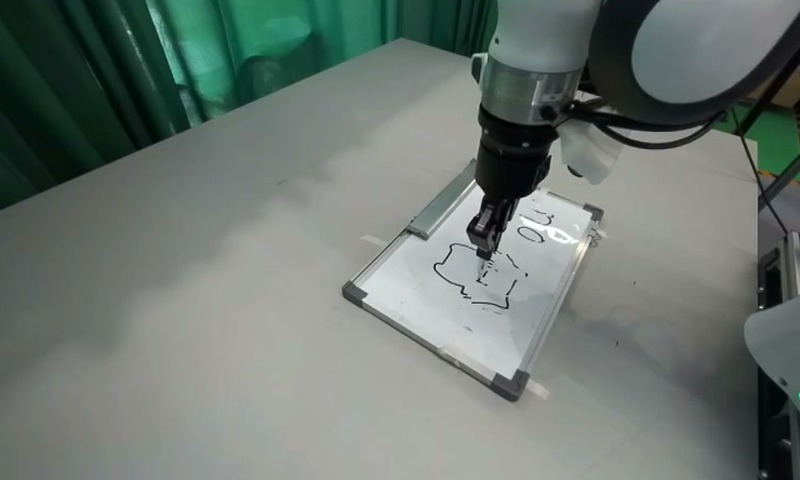}}{2.\ Arm sketching on whiteboard}
\dShot{8.18}{3.42}{\includegraphics[width=3.65cm]{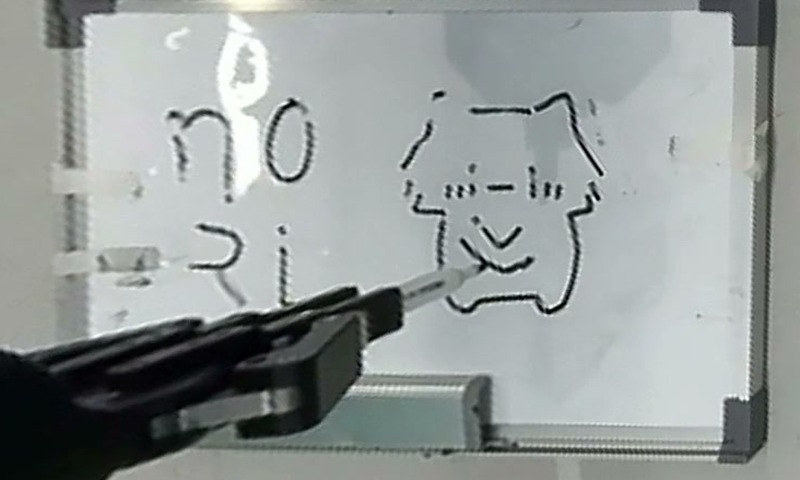}}{3.\ Fine facial stroke detail}
\dShot{12.16}{3.42}{\includegraphics[width=3.65cm]{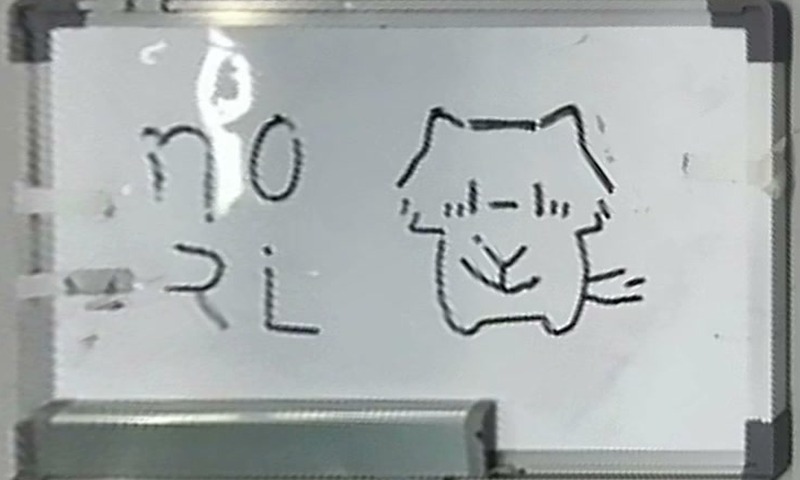}}{4.\ Final real whiteboard output}
\foreach \ax in {4.02,8.00,11.98}{\node[text=wMute,font=\wF{7.6}] at (\ax,4.50) {$\rightarrow$};}

\draw[rounded corners=4.5pt,line width=0.55pt,fill=wTint,draw=wLine] (0,0.00) rectangle (16.00,2.90);
\node[anchor=base west,text=wInk,font=\wF{8.0}\bfseries] at (0.22,2.61) {(d) Real-object observational sketching (pumpkin)};
\node[anchor=base east,text=wMute,font=\wF{6.5}\itshape] at (15.78,2.61) {Physical tabletop object $\to$ shaded whiteboard sketch};
\dShot{0.22}{0.36}{\includegraphics[width=3.65cm]{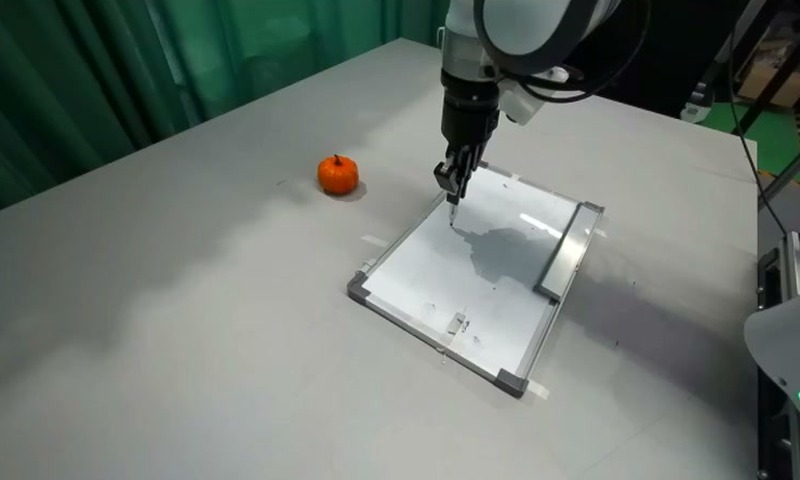}}{1.\ Physical pumpkin beside board}
\dShot{4.20}{0.36}{\includegraphics[width=3.65cm]{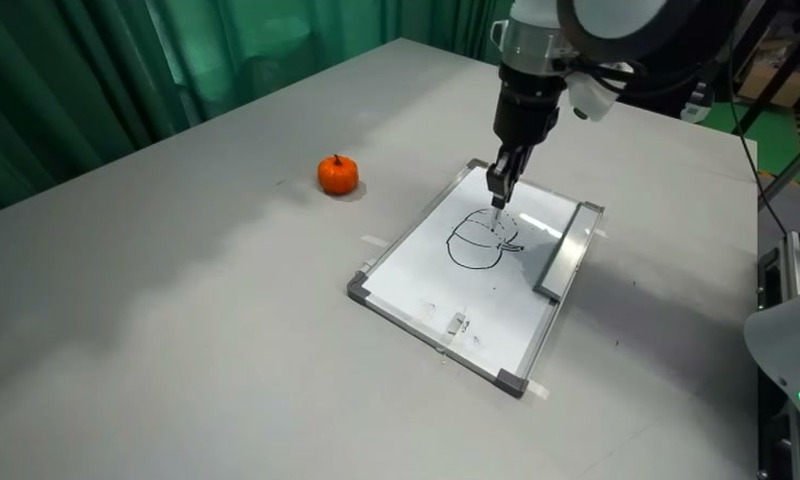}}{2.\ Sketching contour from sight}
\dShot{8.18}{0.36}{\includegraphics[width=3.65cm]{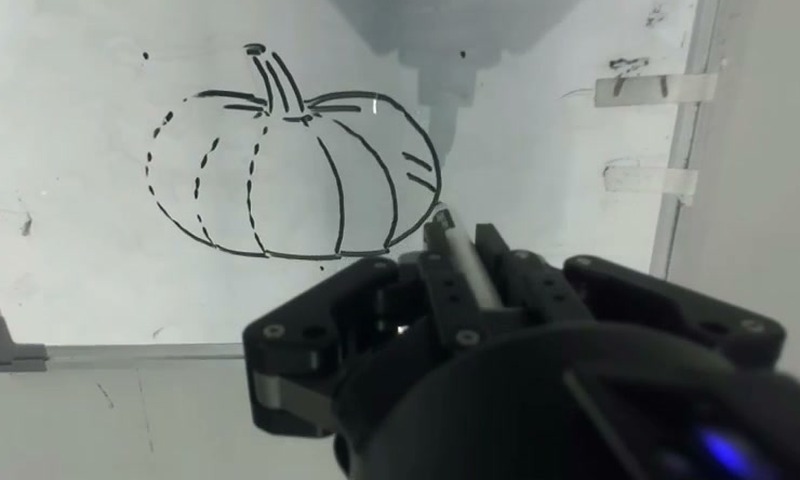}}{3.\ Wrist view adding vertical ribs}
\dShot{12.16}{0.36}{\includegraphics[width=3.65cm]{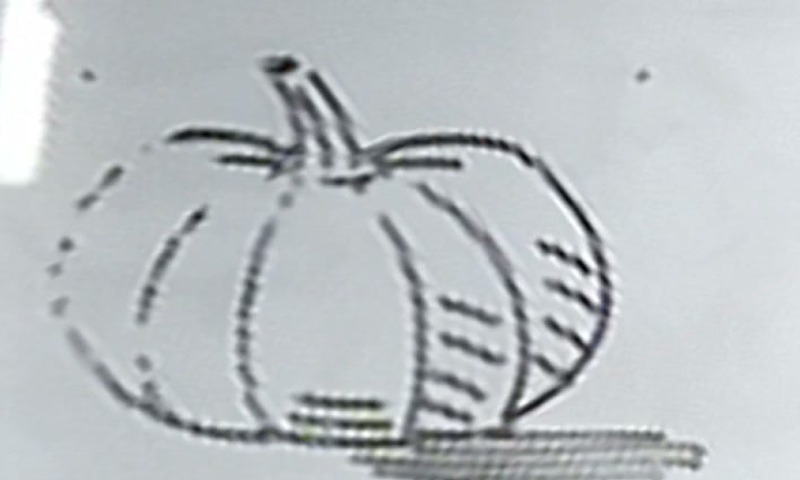}}{4.\ Final shaded pumpkin sketch}
\foreach \ax in {4.02,8.00,11.98}{\node[text=wMute,font=\wF{7.6}] at (\ax,1.44) {$\rightarrow$};}
\end{tikzpicture}}
\vspace{-4pt}
\caption{\textbf{Additional zero-shot real-world demonstrations on Franka.} Running the same simulation-trained \etaRL{} checkpoint with zero real-robot fine-tuning in the \texttt{pi} harness, the agent completes long-horizon geometric assembly (\textbf{a}), active search with mid-episode fall recovery (\textbf{b}), reference-image whiteboard drawing (\textbf{c}), and observational sketching of a physical object placed beside the board (\textbf{d}).}
\label{fig:rl_real_demos}
\end{figure}

\subsubsection{Dual-arm PiPER}
\label{sec:rl_real_piper}
\textbf{Setup.}
The PiPER is an unseen embodiment for \etaRL{}: it appears in none of the training simulators. Two 6-DoF PiPER arms with parallel grippers share one table. A fixed external RGB-D camera covers the workspace and one RGB-D camera on each wrist gives a close view of its gripper; all three are calibrated to a common world frame. The arms have no wrist force sensor. \etaRL{} runs in the \texttt{pi} harness with the \texttt{observe}, \texttt{execute}, and \texttt{submit} tools and a sandboxed Python workspace. Each \texttt{execute} call moves one arm to a Cartesian gripper pose, opens or closes its gripper, or does both. The executor rejects targets that violate joint, table-clearance, or arm-clearance limits and returns the reason to the agent. Objects are localized by the agent itself, either by querying depth at chosen pixels or by triangulating its own bounding boxes across several wrist images.

\textbf{Tasks.}
\begin{itemize}
    \setlength{\itemsep}{1pt}\setlength{\parskip}{0pt}\setlength{\topsep}{2pt}
    \item \emph{Pick and place:} put a named object into a basket. The objects are a cucumber, a ketchup bottle, a bell pepper, a banana, a carrot, and a water bottle. When neither arm can reach both the object and the basket, the arms have to relay the object.
    \item \emph{Tower of Hanoi:} move a stack of two rings from one of three upright posts to the middle post in three legal moves. The instruction also names the arm to use. By our estimate the ring has only about $4\,\mathrm{mm}$ of clearance on each side of the post.
    \item \emph{Bottle uncapping:} one arm lifts and holds the bottle while the other unscrews the cap; both parts are then set down separately on the table.
\end{itemize}

\textbf{Prompts.}
The system prompt describes the robot, the tools, and general manipulation rules, for example for containers, tall objects, or rings on posts. For the Tower of Hanoi, the prompt gives the rules and detailed guidance on grasping and inserting rings, while the agent plans the sequence of moves itself. For bottle uncapping we use a more detailed prompt that guides the agent through each stage: grasping the bottle, aligning with the cap, unscrewing it, and setting down the cap and the bottle.

\textbf{Results.}
Both models are evaluated over 10 trials per task in the same harness with the same controller. \etaRL{} reaches 70\% on pick and place, 20\% on the two-ring Tower of Hanoi, and 20\% on bottle uncapping. \texttt{Qwen Base} reaches 60\% on pick and place and 0\% on each of the other two tasks.

\textbf{Recoveries.}
In the ketchup trial, the left arm set the bottle down in the middle of the table for the right arm and then knocked it over while retreating. The agent localized the fallen bottle again, missed one grasp, and dropped the bottle into the basket on the next attempt, where it came to rest with its nozzle on the rim. With the bell pepper, whose body is wider than the gripper opening, the instruction named the stalk; the agent first closed just above it, measured again, and lifted the pepper by the stalk on its second attempt.

\subsubsection{Open-ended zero-shot demonstrations}
\label{sec:rl_real_demos}
Beyond the controlled $10$-trial benchmarks above, \Cref{fig:rl_real_demos} showcases four open-ended zero-shot demonstrations on Franka using the same simulation-trained \etaRL{} checkpoint and \texttt{pi} harness:
\begin{itemize}
    \setlength{\itemsep}{1pt}\setlength{\parskip}{0pt}\setlength{\topsep}{2pt}
    \item \textbf{Five-cup pyramid (\Cref{fig:rl_real_demos}a):} Aligns three scattered paper cups into an evenly spaced base row and bridges two more onto the upper tier to form a stable $3{+}2$ pyramid.
    \item \textbf{Hidden-block search \& cup cleanup (\Cref{fig:rl_real_demos}b):} Lifts inverted cups to locate and basket the hidden red block, nests all four cups into one stack, and recovers from a tipped stack by rotating the gripper horizontally to pick and basket the full stack as a unit.
    \item \textbf{Reference-image sketching (\Cref{fig:rl_real_demos}c):} Draws the \etaRL{} lettering and cat mascot on a whiteboard from a digital reference image.
    \item \textbf{Real-object sketching (\Cref{fig:rl_real_demos}d):} Perceives a physical miniature pumpkin placed beside the blank whiteboard and sketches its $3\mathrm{D}$ form with stem, vertical contour ribs, and cast-shadow hatching.
\end{itemize}

\section{Conclusion}
\label{sec:rl_conclusion}

Treating embodiment as a native agentic domain lets general multimodal models act as Robot-Use Agents, bringing their full coding, geometric, and control priors to physical manipulation. By exposing lightweight, non-privileged robotics tools across five coding harnesses and pairing them with automated task auditing, pure simulation RL without human demonstrations yields strong out-of-distribution, cross-harness, zero-shot cross-simulator, and sim-to-real generalization across both Franka and unseen dual-arm PiPER platforms while improving general spatial reasoning and coding benchmarks. Closing the remaining gap on fine, contact-rich tasks under noisy perception will require tighter closed-loop wrist visual servoing, stronger long-horizon state tracking, and higher-rate real-world control.

\medskip
\renewcommand{\bibfont}{\small\raggedright}
\bibliographystyle{unsrtnat}
\bibliography{references}

\clearpage
\appendix
\noindent{\Large\bfseries\color{mosiblue}Appendix}\par\medskip
\section{Contributors}
\label{app:contributors}

\noindent\begin{tabularx}{\linewidth}{@{}l>{\raggedright\arraybackslash}X@{}}
\textbf{RL Training:}           & Yitong~Chen$^*$, Jinhao~Wu$^*$ \\[3pt]
\textbf{Evaluation \& Analysis:} & Yitong~Chen$^*$, Jinhao~Wu$^*$, Haocheng~Xu$^*$ \\[3pt]
\textbf{Harness Design:}        & Zezheng~Huai, Yifei~Zhang, Yang~Wang, Changyi~Li, Sixian~Li, Yubang~Wang, Haozhe~Zhang, Jiatong~Zheng \\[3pt]
\textbf{Advisors:}              & Jingjing~Gong, Yang~Gao, Jing~Huo, Jie~Tang, Hechang~Chen, Yuxin~Wang, Kai~Lv, Xipeng~Qiu \\[3pt]
\textbf{Affiliations:}          & Shanghai Innovation Institute, Fudan University, Nanjing University, Jilin University, Zhejiang University \\
\end{tabularx}

\smallskip
\noindent{\footnotesize $^*$Equal contribution (listed alphabetically by last name).}

\medskip
\noindent\textbf{Contact Us}\par\smallskip
\noindent{\small\begin{tabular}{@{}l@{\enspace}l@{\hspace{1.8em}}l@{\enspace}l@{}}
Jinhao Wu     & \href{mailto:652025330032@smail.nju.edu.cn}{\nolinkurl{652025330032@smail.nju.edu.cn}} &
Yitong Chen   & \href{mailto:260108540210@sii.edu.cn}{\nolinkurl{260108540210@sii.edu.cn}} \\[2pt]
Haocheng Xu   & \href{mailto:260114050274@sii.edu.cn}{\nolinkurl{260114050274@sii.edu.cn}} &
Jingjing Gong & \href{mailto:jjgongjj@gmail.com}{\nolinkurl{jjgongjj@gmail.com}} \\
\end{tabular}}

\section{Interface schemas, workspace layout, and wrist F/T sensing}
\label{sec:rl_appendix}
\label{app:interface}
\label{app:ft_sensing}

\Cref{tab:rl_mcp_schema} summarizes the four MCP primitives and read-only \texttt{robot\_sdk/} / \texttt{cuRobo} layout referenced in \Cref{sec:rl_agent}; static robot specs and RGB-D/telemetry outputs are written to workspace files instead of being repeated in tool returns.

\begin{table}[!htb]
\centering\footnotesize
\renewcommand{\arraystretch}{1.04}
\setlength{\tabcolsep}{4pt}
\caption{Core MCP primitives and read-only \texttt{robot\_sdk/} / \texttt{cuRobo} workspace interface exposed in every episode.}
\label{tab:rl_mcp_schema}
\begin{tabularx}{\linewidth}{@{}l>{\raggedright\arraybackslash}X@{}}
\toprule
Primitive / Module & Key capabilities and workspace contract \\
\midrule
\texttt{observe} & Captures multi-view RGB-D frames (up to $1024{\times}768$) and unprojects batched 2D pixel queries into 3D world coordinates; saves images and camera manifests to \texttt{obs/}. \\
\addlinespace[2pt]
\texttt{set\_controller} & Switches control modes (OSC, IK-PD, joint-PD, or custom Python controllers) and configures stiffness/damping gains, null-space posture, compliant $z$-axis force control, and gravity compensation without advancing simulation time. \\
\addlinespace[2pt]
\texttt{execute} & Executes end-effector poses, joint targets, file-based joint waypoint trajectories, dual-arm commands, or custom controller goals with configurable duration, per-call stiffness overrides, and force/pose stop conditions; logs $100\,\mathrm{Hz}$ proprioception and wrist wrench traces. \\
\addlinespace[2pt]
\texttt{submit} & Finalizes the episode trace for the offline deterministic verifier and records the agent's completion rationale for believed-done auditing. \\
\addlinespace[2pt]
\begin{tabular}[t]{@{}l@{}}\texttt{robot\_sdk/} \&\\\texttt{cuRobo}\end{tabular} & Read-only robot specifications and URDF/MJCF geometry (zero scene ground truth), kinematics and controller utilities, and the \texttt{cuRobo} FK/IK/collision-free motion planning API (exposed via Python library and optional MCP tools). \\
\bottomrule
\end{tabularx}
\end{table}

\textbf{Six-axis wrist force-torque sensing.}
On Franka Panda suites (LIBERO, RoboCasa, RoboSuite), episodes expose non-privileged $6$-axis wrist wrench measurements at $100\,\mathrm{Hz}$ in observation snapshots and logged traces. To enforce physical safety, a runner force guard halts excessive transient impacts ($125\,\mathrm{N}$) and the verifier applies sustained-force vetoes ($115\,\mathrm{N}$ on LIBERO/RoboSuite; $150\,\mathrm{N}$ on RoboCasa over extended contact streaks). The dual-arm ALOHA-AgileX robot (RoboTwin~2.0) has no wrist F/T sensor and therefore omits wrench observations and force vetoes while retaining a $300\,\mathrm{N}$ motion guard.

\section{Environment auditing, prompt disambiguation, and online refinement}
\label{app:auditing}
\label{app:rl_prompt_ex}
\label{app:online_refinement}
\label{app:harnesses}

\textbf{Pre-admission auditing and prompt disambiguation.}
Pre-admission and train-time coding-agent audits triage \emph{believed-done} failures (confident \texttt{submit} calls rejected by the verifier) to unify geometric and receptacle predicates, fix simulator physics artifacts (such as depenetration instabilities and switch contact chatter), and resolve missing physical conventions. \Cref{tab:rl_prompt_ex} illustrates the three-setting workspace differences on \texttt{robotwin:open\_\allowbreak microwave} alongside representative cross-benchmark disambiguations; \emph{Audited Prompt} keeps verifier files hidden and clarifies only thresholds, coordinate frames, target parts, or release conditions without providing grasp or trajectory hints.

\begin{table}[!htb]
\centering\footnotesize
\renewcommand{\arraystretch}{1.04}
\setlength{\tabcolsep}{4pt}
\caption{Three-setting workspace comparison on \texttt{robotwin:open\_microwave} (top) and representative \emph{Raw} $\to$ \emph{Audited} disambiguations across simulators (bottom). All evaluation settings share identical SDK tools, robot specs, and safety guardrails.}
\label{tab:rl_prompt_ex}
\begin{tabularx}{\linewidth}{@{}l>{\raggedright\arraybackslash}X@{}}
\toprule
\multicolumn{2}{@{}l}{\textbf{(a) Exact three-setting workspace delta on \texttt{robotwin:open\_microwave}}} \\
\midrule
Setting & Exact workspace inputs exposed to the policy \\
\midrule
Raw Prompt & Upstream instruction (\emph{``Open the microwave.''}) + standard dual-arm embodiment and collision guardrails; verifier files (\texttt{success\_criteria.json}, \texttt{task\_checker.py}) removed. \\
Audited Prompt & Same workspace as \emph{Raw Prompt}, clarifying only the hidden articulation threshold: \emph{``Pull the microwave door open along its hinge arc at least $60\%$ ($\ge 60\%$) of the door's opening range.''} \\
Audited + Criteria & Same instruction as \emph{Audited Prompt}, plus \texttt{Acceptance Criteria} summary and read-only \texttt{task\_checker.py} exposing \texttt{open\_microwave.check\_success} (\texttt{qpos[0] >= limits[0][1] * 0.6}). \\
\midrule
\multicolumn{2}{@{}l}{\textbf{(b) Additional Raw $\to$ Audited physical-convention disambiguations across benchmarks}} \\
\midrule
Benchmark / Task & Upstream \emph{Raw Prompt} $\to$ \emph{Audited Prompt} clarification (zero grasp/waypoint hints) \\
\midrule
\begin{tabular}[t]{@{}l@{}}RoboCasa\\\texttt{OpenToasterOvenDoor}\\\texttt{SlideToasterOvenRack}\end{tabular} & \emph{``Open the toaster oven door.''} / \emph{``Slide the toaster oven rack out.''} $\to$ specifies hidden travel cutoffs: \emph{``until $\ge 90\%$ open''} (door) and \emph{``until $\ge 95\%$ pulled out (or $\le 5\%$ pushed fully in)''} (rack). \\
\addlinespace[2pt]
\begin{tabular}[t]{@{}l@{}}RoboTwin~2.0\\\texttt{blocks\_\allowbreak ranking\_\allowbreak rgb}\end{tabular} & \emph{``Rank the three blocks in order from left to right: red, green, blue.''} $\to$ specifies frame, implicit spacing, and release end-state: \emph{``from left ($-X$) to right ($+X$) in strict order red $\to$ green $\to$ blue (adjacent blocks aligned within $<3\,\mathrm{cm}$ in $Y$ and $<13\,\mathrm{cm}$ in $X$), then open BOTH grippers.''} \\
\addlinespace[2pt]
\begin{tabular}[t]{@{}l@{}}RoboCasa\\\texttt{TurnSinkSpout}\end{tabular} & \emph{``Turn the sink spout to the right.''} $\to$ disambiguates part, reference frame, and angle cutoff: \emph{``swiveling sink spout (distinct from the flow lever) so its final direction is $\ge 30^\circ$ ($\pi/6\,\mathrm{rad}$) toward the requested side (defined facing the sink from the counter front).''} \\
\bottomrule
\end{tabularx}
\end{table}

\textbf{Online trajectory refinement and multi-harness configuration.}
Throughout training, periodic coding-agent reviews of live rollouts caught the mid-training decoding collapse (triggering a single checkpoint rollback and optimizer reset at Step~$313$), while KV-cache hit-rate monitoring guided context-compaction thresholds and static-metadata offloading to preserve shared prompt prefixes. Across the five open-source harnesses (\Cref{sec:rl_agent}), cross-episode memory, telemetry, and swarm features are disabled via config only, while context templates, slimmed MCP schemas, and \texttt{cuRobo} availability (dropout and Python-library vs.\ MCP toggling) are periodically varied during training.

\section{Optimization, training scale, and hyperparameters}
\label{app:rl_opt}

\textbf{Top-$K$ score centering and off-policy stability.}
At any generation context $s$, let $H$ denote the sampler's top-$32$ token set with probabilities $q_v = q(v\mid s)$ and $p_v = p_\theta(v\mid s)$, head masses $q_{\mathrm{mass}}=\sum_{v\in H} q_v$ and $p_{\mathrm{mass}}=\sum_{v\in H} p_v$, and tail ratio $\rho_{\mathrm{tail}} = \max(1-q_{\mathrm{mass}},10^{-6}) / \max(1-p_{\mathrm{mass}},10^{-6})$. Approximating the unrecorded tail $V\setminus H$ by its uniform TIS-weighted mass factor $\alpha = \min(1,\,C_{\mathrm{TIS}}\rho_{\mathrm{tail}})$ ($C_{\mathrm{TIS}}=2.0$) and folding tail terms onto $H$ via $\sum_{v\in V} p_v\nabla_\theta\log p_v = 0$, the gradient of the centering expectation in \Cref{eq:rl_master} reduces to $\sum_{v\in H} r_v\,\nabla_\theta\log p_\theta(v\mid s)$ with stop-gradient residual weights $r_v = \mathrm{sg}\bigl(q_v\min(p_v/q_v, C_{\mathrm{TIS}}) - \alpha p_v\bigr)$, computed analytically via chunked LM-head backward passes. During training, the pass-only token cost in \Cref{eq:rl_reward} activates when $|P_g|\ge 2$ with effort-dependent slope $k(b_g)\in\{0.025, 0.0125, 0.00625\}$ for \texttt{low}/\texttt{medium}/\texttt{xhigh} and effective cost $T_{\mathrm{eff}}(e) = L_{\mathrm{think}} + L_{\mathrm{tool}} + 5\,L_{\mathrm{content/handoff}}$ normalized by the group passing median $\bar{T}_g$ (capped at $0.10$). This is paired with mass-conserving defect-aware advantage rebalancing (zeroing positive advantages and scaling negative advantages by $\kappa=1.5$ on flagged defective turns while rescaling clean tokens to conserve total advantage mass), repetition gating for severe looping, and compaction-turn gating to suppress invalid tool calls during context handoffs.

\textbf{Training scale and single-run stability.}
All $436$ optimizer updates come from a single continuous run initialized from \texttt{Qwen3.8-27B}, spanning $\sim 510\mathrm{K}$ valid trajectories ($2.8\%$ infrastructure failures filtered) across $186$ tasks and five open-source coding harnesses. As capabilities improved, the curriculum expanded from an initial $58$-task pool to $186$ tasks while graduating mastered tasks to keep the active pass rate in a high-gradient regime. Across the entire run, online audits required only a single checkpoint rollback (triggered by the Step~$313$ decoding collapse) before training stabilized through Step~$436$. Uniform sampling kept cumulative training success nearly identical across all five harnesses ($51.3\%$--$53.7\%$, a $2.4\,\mathrm{pp}$ spread), and behavioral telemetry on the final policy ($N=1{,}967$ logged evaluation trajectories) confirms that failures are dominated by token-budget exhaustion ($68.3\%$) compared to wall-clock timeouts ($0.2\%$). \Cref{tab:rl_setup} summarizes the training and evaluation hyperparameters.

\begin{table}[!htb]
\centering\footnotesize
\renewcommand{\arraystretch}{1.05}
\setlength{\tabcolsep}{4pt}
\caption{RL training and evaluation setup and hyperparameters.}
\label{tab:rl_setup}
\begin{tabularx}{\linewidth}{@{}l>{\raggedright\arraybackslash}X@{}}
\toprule
Setting & Value \\
\midrule
Base model & \texttt{Qwen3.8-27B} (BF16 forward/rollout; FP32 FSDP2 master weights and buffers) \\
Training tasks & $186$ tasks across $5$ suites: LIBERO ($29$ Spatial/Object/Goal + $81$ LIBERO-90), RoboCasa ($34$), RoboTwin~2.0 ($33$), RoboSuite ($6$), and obstacle wiping ($3$); zero overlap with LIBERO-10, LIBERO-Pro, RoboDojo, or VLABench \\
Evaluation suites & $491$ tasks across $8$ suites ($183$ seen, excluding the $3$ custom wiping tasks; $308$ OOD, $62.7\%$: $55$ unseen base tasks carved out from training suites + $200$ LIBERO-Pro variants + $3$ RoboDojo tasks + $50$ VLABench task--track combinations): $438$ multi-simulator tasks across $6$ suites plus unseen-simulator RoboDojo and VLABench \\
RL algorithm & Episode-normalized Dr.GRPO (\Cref{eq:rl_master}), top-$32$ score centering, token-level TIS ($C_{\mathrm{TIS}}=2.0$), and defect-aware advantage rebalancing ($\kappa=1.5$); zero explicit KL or entropy penalty \\
Reward & Deterministic binary task and safety verifier + repetition gate (\Cref{eq:rl_reward}), with pass-only effort-conditioned channel-weighted token cost (capped at $0.10$, $|P_g|\ge 2$) \\
Batch \& staleness & $64$ groups of $8$ rollouts ($512$ episodes/update); off-policy lag capped at $4$ updates \\
Optimization & FP32 AdamW ($\text{lr}=1\times 10^{-6}$ constant, weight decay $0.01$, grad clip $1.0$, $\epsilon=10^{-8}$ backbone / $5\times 10^{-8}$ vocab) \\
Sampling & vLLM ($T=1.0$, $\text{top-}p=1.0$, full vocabulary) across $5$ uniform open-source harnesses \\
Context \& effort & $256\mathrm{K}$ context window ($250\mathrm{K}$ standard response budget); reasoning effort annealed from \texttt{xhigh} to \texttt{medium}, then mixed $0.25/0.50/0.25$ (\texttt{low}/\texttt{medium}/\texttt{xhigh}) \\
Infrastructure & Decoupled FSDP2 + Ulysses $\mathrm{SP}=8$ trainer and elastic asynchronous rollout workers; $\sim 510\mathrm{K}$ valid trajectories driving $436$ updates of $512$ episodes \\
\bottomrule
\end{tabularx}
\end{table}

\section{Evaluation protocol and per-suite LIBERO breakdown}
\label{app:rl_ablation}
\label{app:rl_libero_breakdown}

\textbf{Multi-simulator paired protocol.}
All three evaluation settings (\emph{Raw Prompt}, \emph{Audited Prompt}, and \emph{Audited + Criteria}) cover the same $438$ tasks across six suites with $5$ fixed seeds per task ($2{,}190$ planned episodes per setting), locking task instances, deterministic $5$-harness rotation, sampling ($T=1.0$, $\text{top-}p=1.0$), \texttt{medium} effort, and output-token caps ($250\mathrm{K}$; $320\mathrm{K}$ on $11$ long tasks).
Each task is assigned to one harness by task index modulo~$5$, so each harness covers a different set of $87$--$88$ tasks; the per-harness rates in \Cref{fig:rl_curves}b show that the policy works in every harness and are not a controlled comparison between harnesses.
Episodes pass only if they satisfy task completion, physical safety, and output validity; timeouts and invalid outputs count as failures, while rare simulator crashes are excluded (none under \emph{Audited} or \emph{Audited + Criteria}, and two episodes under \emph{Raw}).
Overall micro accuracy reaches $68.2\%$ under \emph{Raw Prompt}, $79.7\%$ under \emph{Audited Prompt}, and $79.3\%$ under \emph{Audited + Criteria}.
RoboSuite ($11$ tasks: $49.1\% / 70.9\% / 74.5\%$) is omitted as a standalone column in \Cref{tab:rl} due to its small size but included in the $438$-task aggregate; CV-Bench in \Cref{tab:rl_qa} reports the official 2D/3D macro average.
Auditing $49$ prompt-sensitive tasks ($\Delta \le -60\,\mathrm{pp}$ plus representative LIBERO drops) finds that $85.0\%$ of \emph{Raw Prompt} failures end in \emph{believed-done} \texttt{submit()} calls and $85.7\%$ stem from missing physical conventions.

\textbf{Unseen simulators and external baselines.}
\begin{itemize}
\item \textbf{RoboDojo (zero-shot):} Evaluated under the \texttt{pi} harness (\Cref{fig:rl_ablation}), achieving $64.0\%/66.7\%/69.3\%$ on \texttt{general\_pickup}, $25.3\%/26.0\%/28.7\%$ on \texttt{stack\_bowls}, and $20.7\%/20.7\%/21.3\%$ on \texttt{solve\_equation}; PEAR uses its LIBERO-only checkpoint zero-shot ($39.9\% / 0.7\% / 12.2\%$).
\item \textbf{VLABench (zero-shot):} Evaluated on the official $5$-Track suite ($50$ task--track groups $\times$ first $5$ frozen episodes, $60\,\mathrm{s}$ simulation cap, deterministic $5$-harness rotation, unmodified official instructions, i.e., \emph{Raw Prompt}, with read-only criteria; tracks listed in \Cref{tab:rl_tasks}), reaching $76.0\%$ vs.\ $24.0\%$ for \texttt{Qwen Base}, $17.2\%$ for PEAR, and $3.6\%$ for Neso-27B under their native protocols (with the same $60\,\mathrm{s}$ simulation cap).
\item \textbf{External baselines on standard suites:} Evaluated under their native harnesses ($5$ seeds per task, audited prompts, $250\mathrm{K}$ token cap, zero simulator crashes), PEAR achieves $25.1\%$ on RoboCasa ($47$ tasks) and $17.2\%$ on RoboTwin~2.0 ($50$ tasks), while Neso-27B achieves $28.9\%$ and $10.8\%$. On LIBERO-40 under its native Codex/MCP protocol, Neso-27B~\citep{neso} (trained on LIBERO-Spatial) scores $26.5\%$ overall (Spatial $66.0\%$, Goal $32.0\%$, Object $6.0\%$, Long $2.0\%$).
\end{itemize}

\textbf{Per-suite LIBERO breakdown.}
\Cref{tab:rl_libero_suites} disaggregates \etaRL{} accuracy across LIBERO-Std ($130$ tasks) and OOD LIBERO-Pro ($200$ tasks) by suite and perturbation axis.

\begin{table}[!htb]
\centering\scriptsize
\renewcommand{\arraystretch}{0.83}
\setlength{\tabcolsep}{4pt}
\vspace{-2pt}
\caption{\etaRL{} per-suite LIBERO-Std ($130$ tasks) and OOD LIBERO-Pro ($200$ tasks) success rates across evaluation settings ($5$ paired seeds/task).}
\label{tab:rl_libero_suites}
\begin{tabular*}{\linewidth}{@{\extracolsep{\fill}}lcccc@{}}
\toprule
Benchmark / Slice & Tasks & Raw Prompt & Audited Prompt & Audited + Criteria \\
\midrule
\multicolumn{5}{@{}l}{\textbf{(a) LIBERO-Std (130 tasks: LIBERO-40 + LIBERO-90)}} \\
\midrule
\texttt{libero\_spatial} & 10 & \textbf{100.0\%} & 98.0\% & 98.0\% \\
\texttt{libero\_object}  & 10 & 98.0\% & \textbf{100.0\%} & 98.0\% \\
\texttt{libero\_goal}    & 10 & 82.0\% & 80.0\% & \textbf{84.0\%} \\
\texttt{libero\_10} (Long, OOD) & 10 & 58.0\% & 62.0\% & \textbf{68.0\%} \\
\textbf{LIBERO-40 Subtotal} & \textbf{40} & \textbf{84.5\%} & \textbf{85.0\%} & \textbf{87.0\%} \\
\texttt{libero\_90}      & 90 & 65.8\% & \textbf{87.3\%} & 86.9\% \\
\textbf{LIBERO-Std Total} & \textbf{130} & \textbf{71.5\%} & \textbf{86.6\%} & \textbf{86.9\%} \\
\midrule
\multicolumn{5}{@{}l}{\textbf{(b) LIBERO-Pro (200 OOD tasks across 5 perturbation axes)}} \\
\midrule
By suite: \texttt{libero\_spatial} & 50 & 93.2\% & \textbf{98.0\%} & 97.2\% \\
By suite: \texttt{libero\_object}  & 50 & 94.8\% & 95.2\% & \textbf{96.8\%} \\
By suite: \texttt{libero\_goal}    & 50 & 72.8\% & \textbf{74.4\%} & \textbf{74.4\%} \\
By suite: \texttt{libero\_10} (Pro-10) & 50 & 50.8\% & \textbf{60.8\%} & 60.4\% \\
\addlinespace[1pt]
By axis: \texttt{lan} (language)   & 40 & 84.0\% & 87.5\% & \textbf{88.0\%} \\
By axis: \texttt{swap} (position)  & 40 & 79.5\% & \textbf{86.0\%} & 84.0\% \\
By axis: \texttt{object} (replace) & 40 & 73.5\% & \textbf{75.5\%} & \textbf{75.5\%} \\
By axis: \texttt{task} (goal)      & 40 & 69.8\% & 76.5\% & \textbf{77.5\%} \\
By axis: \texttt{layout} (scene)   & 40 & 82.5\% & 85.0\% & \textbf{86.0\%} \\
\textbf{LIBERO-Pro Total} & \textbf{200} & \textbf{77.9\%} & \textbf{82.1\%} & \textbf{82.2\%} \\
\bottomrule
\end{tabular*}
\vspace{-4pt}
\end{table}

\section{Complete RL training and evaluation task inventory}
\label{app:rl_tasks}

\Cref{tab:rl_tasks} lists all $183$ standard-benchmark RL training tasks and $491$ evaluation tasks across every simulator, separating in-distribution (\textbf{ID}) and strictly held-out (\textbf{OOD}, zero training overlap) splits (excluding three early warm-up wiping tasks). The mid-training OOD curves in \Cref{fig:rl_curves}a track LIBERO-10 ($10$), LIBERO-Pro ($200$), VLABench ($50$), and the $10$-task pre-expansion RoboTwin~2.0 holdout (marked $^*$ in \Cref{tab:rl_tasks}).

\begin{table}[!htb]
\centering\fontsize{6.6}{7.7}\selectfont
\renewcommand{\arraystretch}{0.86}
\setlength{\tabcolsep}{3.5pt}
\vspace{-2pt}
\caption{Complete vertical inventory of standard-benchmark RL training ($183$) and evaluation ($491$: $183$ ID / $308$ OOD) tasks by benchmark.}
\label{tab:rl_tasks}
\begin{tabularx}{\linewidth}{@{}llcc>{\raggedright\arraybackslash}X@{}}
\toprule
Benchmark & Split & RL & Eval & Task names / indices \\
\midrule
LIBERO-40
  & \textbf{ID}  & 29 & 29 & \texttt{libero\_spatial}: 0--9 (10); \texttt{libero\_object}: 0--9 (10); \texttt{libero\_goal}: 0--4, 6--9 (9) \\
  & \textbf{OOD} & 0  & 11 & \texttt{libero\_goal}: 5 (1); \texttt{libero\_10} (Long): 0--9 (10) \\
\midrule
LIBERO-90
  & \textbf{ID}  & 81 & 81 & \texttt{libero\_90}: 0--89 excluding \{6, 20, 22, 23, 44, 68, 70, 72, 89\} \\
  & \textbf{OOD} & 0  & 9  & \texttt{libero\_90}: \{6, 20, 22, 23, 44, 68, 70, 72, 89\} \\
\midrule
LIBERO-Pro
  & \textbf{OOD} & 0  & 200 & Perturbed variants on all $4$ LIBERO-40 suites (\texttt{spatial}, \texttt{object}, \texttt{goal}, \texttt{10}) $\times$ $5$ axes (\texttt{object}, \texttt{swap}, \texttt{task}, \texttt{lan}, \texttt{layout}), indices 0--9 each \\
\midrule
RoboSuite
  & \textbf{ID}  & 6  & 6  & Door, NutAssemblySquare, PickPlaceCan, PickPlaceCereal, PickPlaceSingle, Stack \\
  & \textbf{OOD} & 0  & 5  & Lift, NutAssemblyRound, PickPlaceBread, PickPlaceMilk, ToolHang \\
\midrule
RoboCasa
  & \textbf{ID}  & 34 & 34 & AddIceCubes, AdjustWaterTemperature, CheesyBread, ClearCuttingBoard, CloseBlenderLid, CloseMicrowave, CloseStandMixerHead, FryingPanAdjustment, OpenBlenderLid, OpenElectricKettleLid, OpenMicrowave, OpenToasterOvenDoor, PackDessert, PickPlaceCounterToBlender, PickPlaceCounterToSink, PickPlaceCounterToStandMixer, PickPlaceCounterToStove, PickPlaceCounterToToasterOven, PickPlaceDrawerToCounter, PickPlaceMicrowaveToCounter, PickPlaceSinkToCounter, PickPlaceToasterOvenToCounter, PickPlaceToasterToCounter, SlideToasterOvenRack, TurnOffMicrowave, TurnOffSinkFaucet, TurnOffStove, TurnOnBlender, TurnOnMicrowave, TurnOnSinkFaucet, TurnOnStove, TurnOnToaster, TurnOnToasterOven, TurnSinkSpout \\
  & \textbf{OOD} & 0  & 13 & AdjustToasterOvenTemperature, CloseElectricKettleLid, CloseToasterOvenDoor, CoffeeServeMug, CoffeeSetupMug, LowerHeat, MakeIcedCoffee, OpenStandMixerHead, PickPlaceCabinetToCounter, PickPlaceCounterToDrawer, PickPlaceStoveToCounter, StartCoffeeMachine, TurnOnElectricKettle \\
\midrule
RoboTwin~2.0
  & \textbf{ID}  & 33 & 33 & adjust\_\allowbreak bottle, blocks\_\allowbreak ranking\_\allowbreak rgb, blocks\_\allowbreak ranking\_\allowbreak size, click\_\allowbreak bell, dump\_\allowbreak bin\_\allowbreak bigbin, lift\_\allowbreak pot, move\_\allowbreak pillbottle\_\allowbreak pad, move\_\allowbreak playingcard\_\allowbreak away, move\_\allowbreak stapler\_\allowbreak pad, open\_\allowbreak laptop, open\_\allowbreak microwave, pick\_\allowbreak diverse\_\allowbreak bottles, pick\_\allowbreak dual\_\allowbreak bottles, place\_\allowbreak a2b\_\allowbreak left, place\_\allowbreak bread\_\allowbreak skillet, place\_\allowbreak burger\_\allowbreak fries, place\_\allowbreak can\_\allowbreak basket, place\_\allowbreak cans\_\allowbreak plasticbox, place\_\allowbreak container\_\allowbreak plate, place\_\allowbreak dual\_\allowbreak shoes, place\_\allowbreak empty\_\allowbreak cup, place\_\allowbreak mouse\_\allowbreak pad, place\_\allowbreak object\_\allowbreak basket, place\_\allowbreak object\_\allowbreak scale, place\_\allowbreak phone\_\allowbreak stand, put\_\allowbreak bottles\_\allowbreak dustbin, put\_\allowbreak object\_\allowbreak cabinet, rotate\_\allowbreak qrcode, stack\_\allowbreak blocks\_\allowbreak three, stack\_\allowbreak blocks\_\allowbreak two, stack\_\allowbreak bowls\_\allowbreak three, stack\_\allowbreak bowls\_\allowbreak two, turn\_\allowbreak switch \\
  & \textbf{OOD} & 0  & 17 & beat\_\allowbreak block\_\allowbreak hammer, click\_\allowbreak alarmclock$^*$, grab\_\allowbreak roller$^*$, handover\_\allowbreak block, handover\_\allowbreak mic$^*$, hanging\_\allowbreak mug, move\_\allowbreak can\_\allowbreak pot$^*$, place\_\allowbreak a2b\_\allowbreak right$^*$, place\_\allowbreak bread\_\allowbreak basket$^*$, place\_\allowbreak fan, place\_\allowbreak object\_\allowbreak stand$^*$, place\_\allowbreak shoe$^*$, press\_\allowbreak stapler, scan\_\allowbreak object, shake\_\allowbreak bottle$^*$, shake\_\allowbreak bottle\_\allowbreak horizontally, stamp\_\allowbreak seal$^*$ \\
\midrule
RoboDojo & \textbf{OOD} & 0  & 3  & \texttt{general\_pickup}, \texttt{stack\_bowls}, \texttt{solve\_equation} (unseen simulator, zero-shot) \\
\midrule
VLABench & \textbf{OOD} & 0  & 50 & Official $5$-Track suite (\texttt{track\_1\_in\_distribution}, \texttt{track\_2\_cross\_category}, \texttt{track\_3\_common\_sense}, \texttt{track\_4\_semantic\_instruction}, \texttt{track\_6\_unseen\_texture}): $10$ tasks each (\texttt{select\_painting}, \texttt{select\_book}, \texttt{select\_drink}, \texttt{select\_chemistry\_tube}, \texttt{select\_poker}, \texttt{select\_mahjong}, \texttt{select\_toy}, \texttt{select\_fruit}, \texttt{add\_condiment}, \texttt{insert\_flower}; \texttt{track\_3} replaces poker/mahjong with \texttt{select\_nth\_largest\_poker} and \texttt{select\_unique\_type\_mahjong}); first $5$ official episodes each, zero-shot \\
\midrule
\textbf{Total} & --- & \textbf{183} & \textbf{491} & \textbf{183 ID} ($37.3\%$) + \textbf{308 OOD} ($62.7\%$: $108$ unseen base/track tasks + $200$ LIBERO-Pro variants) \\
\bottomrule
\end{tabularx}
\end{table}

\end{document}